%% file: main.tex
\pdfoutput=1
\documentclass[10pt,twocolumn,letterpaper]{article}

\usepackage[pagenumbers]{styles/cvpr}

\input{preamble}
\input{numbers}

\definecolor{cvprblue}{rgb}{0.21,0.49,0.74}
\usepackage[breaklinks,colorlinks,allcolors=cvprblue]{hyperref}

\title{Blind One-to-Any Image Restoration\\ via a Degradation-Aligned Feature Frame}

\author{Jinook Lee \qquad Hong-Goo Kang \qquad Moon Gi Kang\\
School of Electrical and Electronic Engineering, Yonsei University\\
{\tt\small \{jin727, hgkang, mkang\}@yonsei.ac.kr}
}

\begin{document}

\twocolumn[{%
\renewcommand\twocolumn[1][]{#1}%
\maketitle
\vspace{-2.5em}
\begin{center}
  \captionsetup{hypcap=false}%
  \begin{tikzpicture}[inner sep=0pt, outer sep=0pt, font=\footnotesize]
    \pgfmathsetlengthmacro{\pw}{0.143\linewidth}
    \pgfmathsetlengthmacro{\gap}{0.005\linewidth}
    \foreach \k/\x in {input/0, out_rain/1, out_haze/2, out_both/3, out_absent/4} {
      \node[anchor=north west] (\k) at ({\x*(\pw+\gap)+(\x>0)*2*\gap},0) {\includegraphics[width=\pw]{figures/teaser/\k.png}};
    }
    \node[anchor=south, align=center] at ($(input.north)+(0,3pt)$) {input\strut\\[-1pt]{\scriptsize rain + haze present\strut}};
    \node[anchor=south, align=center] at ($(out_rain.north)+(0,3pt)$) {remove \{rain\}\strut\\[-1pt]{\scriptsize rain removed, haze kept\strut}};
    \node[anchor=south, align=center] at ($(out_haze.north)+(0,3pt)$) {remove \{haze\}\strut\\[-1pt]{\scriptsize haze removed, rain kept\strut}};
    \node[anchor=south, align=center] at ($(out_both.north)+(0,3pt)$) {remove \{rain, haze\}\strut\\[-1pt]{\scriptsize both removed\strut}};
    \node[anchor=south, align=center] at ($(out_absent.north)+(0,3pt)$) {remove \{noise\}\strut\\[-1pt]{\scriptsize absent: unchanged\strut}};
    \draw[figgray, thin] ($(input.north east)!0.5!(out_rain.north west)+(0,0)$) -- ($(input.south east)!0.5!(out_rain.south west)$);
    \draw[decorate, decoration={brace, mirror, amplitude=3pt}, figblue] ($(out_rain.south west)+(0,-3pt)$) -- ($(out_absent.south east)+(0,-3pt)$)
      node[midway, below=5pt, text=figblue] {one network, one forward pass per request, no text or classifier};
    \draw[figgray, densely dashed, thin] ($(out_absent.north east)+(0.011\linewidth,16pt)$) -- ($(out_absent.south east)+(0.011\linewidth,-4pt)$);
    \begin{scope}[shift={($(out_absent.north east)+(0.042\linewidth,0)$)}]
      \pgfmathsetlengthmacro{\qw}{0.094\linewidth}
      \pgfmathsetlengthmacro{\qh}{0.5*\pw}
      \foreach \i/\j/\txt/\col/\fc in {0/0/{text or\\classifier\\[1pt]{\tiny\cite{onerestore,cure}}}/black!70/figgray!6,
                                       1/0/{\textbf{\footnotesize ours}}/figblue/figblue!6,
                                       0/1/{type as\\text\\[1pt]{\tiny\cite{instructir,dfpir}}}/black!70/figgray!6,
                                       1/1/{blind\\all-in-one\\[1pt]{\tiny\cite{airnet,promptir,adair}}}/black!70/figgray!6} {
        \node[draw=figgray!60, fill=\fc, text width={\qw-2pt}, minimum height=\qh, inner sep=1pt, anchor=north west, align=center, font=\scriptsize\linespread{0.9}\selectfont, text=\col]
          at ({\i*\qw},{-\j*\qh}) {\txt};
      }
      \node[anchor=south, font=\scriptsize, align=center] at ({0.5*\qw},2pt) {non-blind\strut};
      \node[anchor=south, font=\scriptsize, align=center] at ({1.5*\qw},2pt) {blind\strut};
      \node[anchor=south, rotate=90, font=\scriptsize] at (-2pt,{-0.5*\qh}) {one-to-any\strut};
      \node[anchor=south, rotate=90, font=\scriptsize] at (-2pt,{-1.5*\qh}) {all-in-one\strut};
    \end{scope}
  \end{tikzpicture}
  
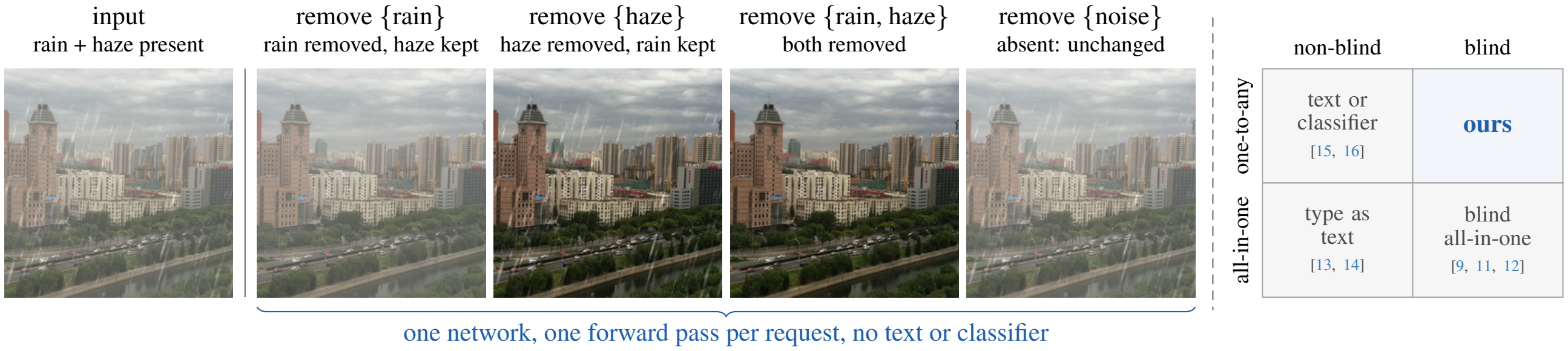
\captionof{figure}{One blind network, any request. Given an input image corrupted by rain and haze, the same network selectively removes only rain, only haze, or both, as specified by a $K$-bit request vector $S$ spanning $K$ degradation types. Furthermore, the model returns the input unchanged when $S$ specifies only the absent noise. Inset: Unlike non-blind methods, which rely on text prompts or an auxiliary classifier, and blind all-in-one methods, which accept no external guidance, our model remains strictly blind while executing any removal request.}
  \label{fig:teaser}
\end{center}
\vspace{0.2em}
}]

\begin{abstract}
Blind all-in-one image restoration (IR) identifies and removes the present degradations within the network, whereas non-blind all-in-one IR relies on external degradation priors supplied via textual prompts processed by a text encoder or predictions from an auxiliary classifier.
In practice, however, users often want only a subset of degradations removed, specifying what to remove rather than what the image contains.
For example, a pipeline set to remove noise while keeping rain must also handle scenes without rain or noise.
We formalize this setting as blind one-to-any IR, which neither framework supports: blind methods lack request-level control, while non-blind methods must be told which degradations are present.
To bridge this gap, we inspect pretrained blind networks and observe that shallow encoder features passed via skip connections already separate each degradation linearly, though along arbitrary trained directions.
We therefore propose a degradation-aligned feature frame that fixes one orthogonal block per degradation type in these skip-connection features, so a request removes its target degradations by projection without a text encoder, classifier, or added parameters.
We enforce this alignment with two losses that route each degradation into its block while keeping clean content outside the frame, and train across all degradation subsets.
Consequently, one network executes all $2^K$ requests over $K$ degradation types in a single forward pass each, including requests for absent degradations.
Our method achieves superior performance in both the one-to-any and all-in-one settings.
\end{abstract}

\section{Introduction}
\label{sec:intro}

Deep neural networks have replaced hand-crafted priors~\cite{bm3d,dcp} for single degradations such as noise~\cite{dncnn,ffdnet}, rain~\cite{jorder,prenet}, and haze~\cite{dehazenet,aodnet}.
Moving beyond single-degradation models, all-in-one image restoration (IR) addresses multiple degradation types within one network~\cite{airnet,transweather,promptir,adair}, splitting into \emph{blind} and \emph{non-blind} paradigms.
Blind all-in-one IR takes only the degraded image, infers the present degradations internally, and removes all of them.
Conversely, non-blind all-in-one IR relies on external cues, such as text prompts from a text encoder~\cite{instructir,dfpir,onerestore} or an auxiliary classifier~\cite{onerestore,cure}, to specify which degradations exist in the input.
Standard all-in-one benchmarks primarily evaluate the blind setting~\cite{promptir,adair,moce-ir}.

In practice, however, users often want to remove only a subset of degradations.
In a night shot through a wet window, one may suppress sensor noise while keeping rain streaks for atmosphere, or retain haze in a landscape as a depth cue (\cref{fig:teaser}).
Such a preference specifies which degradation types \emph{to remove} rather than what is \emph{present}, and is often set before inspecting individual images, as when a pipeline removes noise but keeps rain across a photo collection or video stream with varying weather.

We formalize this setting as \emph{blind one-to-any IR}.
Given only a degraded image and a request specifying a subset of $K$ degradation types, a single network autonomously identifies the present degradations.
For any of the $2^K$ requests, it removes only the requested degradations that are present while preserving content and unrequested degradations in one forward pass.
Because requests are set independently of image content, a request may include an absent degradation, which the network must ignore.
For an image with noise and rain, \{\text{noise}\} removes noise and keeps rain, while \{\text{noise}, \text{haze}\} yields the identical output since haze is absent.
With the default request of all $K$ types, the task reduces to blind all-in-one IR.
 
Our proposed paradigm differs fundamentally from both non-blind and blind all-in-one frameworks.
Non-blind methods~\cite{onerestore,cure} allow selective removal, but require external knowledge of which degradations are present via user text or an auxiliary classifier.
Blind methods need no external labels, yet lack a request interface and only execute full removal.
Neither paradigm simultaneously achieves blind inference and request-level control.

\begin{figure}[t]
  \centering
  \definecolor{obsrain}{HTML}{1B9E77}
  \definecolor{obshaze}{HTML}{984EA3}
  \begin{tikzpicture}[font=\footnotesize]
    \begin{axis}[name=sc, scale only axis, width=0.40\linewidth, height=3.0cm,
        xmin=-28, xmax=19.5, ymin=-5, ymax=4.4, xtick=\empty, ytick=\empty, clip=false,
        axis lines=left, axis line style={black!60, -{Stealth[length=3pt]}},
        xlabel={discriminant axis 1}, ylabel={axis 3}, label style={font=\scriptsize},
        xlabel style={at={(0.5,0)}, anchor=north, yshift=-2pt}, ylabel style={at={(0,0.5)}, anchor=south, yshift=2pt},
        scatter/classes={0={mark=*, figblue!40}, 1={mark=*, figblue!70}, 2={mark=*, figblue}, 3={mark=*, obsrain}, 4={mark=*, obshaze}}]
      \addplot[scatter, only marks, mark size=0.8pt, fill opacity=0.85, draw opacity=0, scatter src=explicit symbolic]
        table[x=x, y=y, meta=cls] {figures/obs/lda2d_adair.dat};
      \node[anchor=south, font=\scriptsize, text=figblue!55] at (axis cs:-0.2,2.6) {$\sigma$15};
      \node[anchor=south, font=\scriptsize, text=figblue!75] at (axis cs:-9.4,2.6) {$\sigma$25};
      \node[anchor=south, font=\scriptsize, text=figblue] at (axis cs:-23.5,2.6) {$\sigma$50};
      \node[anchor=east, font=\scriptsize, text=obsrain] at (axis cs:15.0,1.8) {rain};
      \node[anchor=east, font=\scriptsize, text=obshaze] at (axis cs:15.0,-2.3) {haze};
    \end{axis}
    \begin{axis}[name=rc, at={($(sc.south east)+(0.15\linewidth,0)$)}, anchor=south west, scale only axis, width=0.36\linewidth, height=3.0cm,
        ybar=0.6pt, bar width=3.4pt, ymin=0, ymax=1.12, ytick={0,0.5,1}, ylabel={recall}, ylabel style={font=\footnotesize},
        xtick={0,1,2,3,4}, xmin=-0.6, xmax=4.6, xticklabels={$\sigma$15, $\sigma$25, $\sigma$50, rain, haze},
        xticklabel style={font=\scriptsize, text height=1.6ex, text depth=0.4ex, inner sep=1pt},
        tick label style={font=\footnotesize}, axis lines*=left, ymajorgrids, grid style={black!12}, clip=false,
        legend style={at={(0.5,1.03)}, anchor=south, legend columns=2, draw=none, font=\scriptsize, /tikz/every even column/.append style={column sep=6pt}},
        legend image code/.code={\draw[#1, draw=none] (0cm,-0.08cm) rectangle (0.2cm,0.14cm);}]
      \addplot[fill=black!35, draw=none] table[x=x, y=promptir] {figures/obs/recall5.dat};
      \addlegendentry{PromptIR}
      \addplot[fill=figred!70, draw=none] table[x=x, y=adair] {figures/obs/recall5.dat};
      \addlegendentry{AdaIR}
      \draw[black!60, densely dashed, thin] (axis cs:-0.6,0.2) -- (axis cs:4.6,0.2);
    \end{axis}
    \coordinate (capy) at ($(rc.outer south)+(0,-3pt)$);
    \node[anchor=north] at (sc.south |- capy) {(a) feature shifts of AdaIR};
    \node[anchor=north] at (rc.south |- capy) {(b) recall per type};
  \end{tikzpicture}
  \caption{Linear identification of degradations from the feature shifts they induce at the first encoder stage. (a) Held-out images of AdaIR projected onto the first and third linear discriminant axes. (b) Per-type recall for PromptIR and AdaIR, with chance marked by the dashed line.}
  \label{fig:obs}
\end{figure}
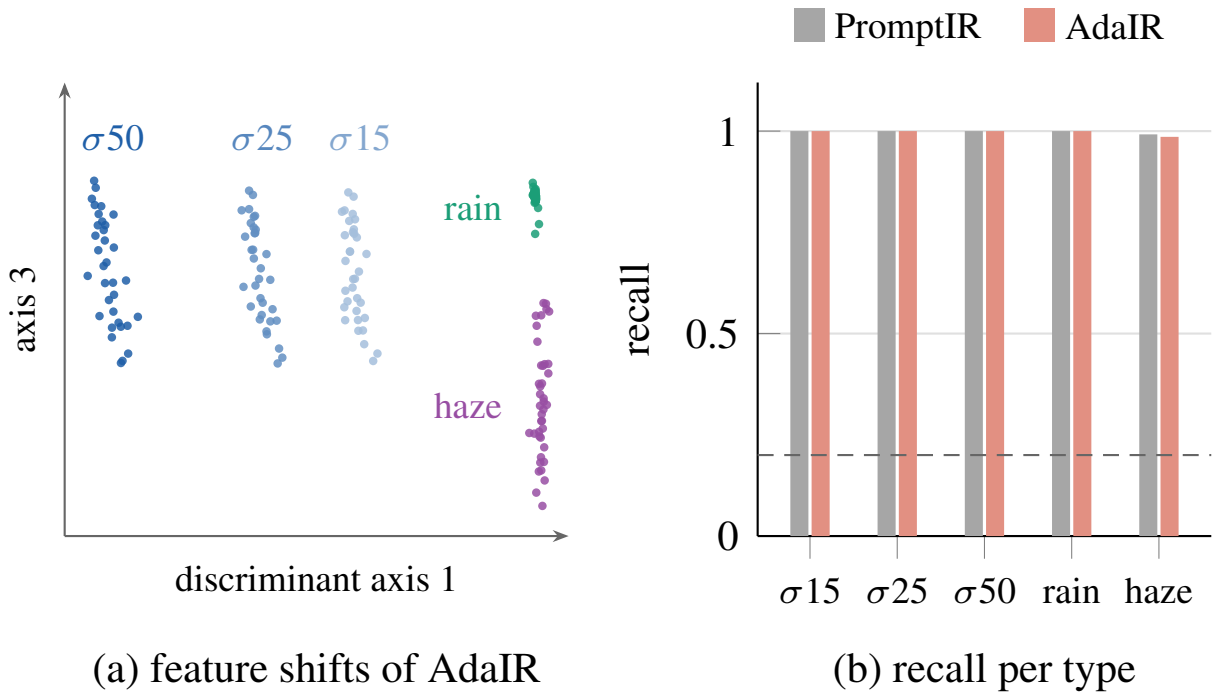

To bridge this gap without external predictors, we inspect the high-resolution latent features extracted by shallow encoder stages and passed via skip connections in pretrained blind networks.
We observe that the feature shift induced by each degradation, the difference between the skip-connection features of a degraded input and its clean version, is already linearly separable (\cref{fig:obs}).
Fitting a linear discriminant on these shifts at the first encoder stage of PromptIR~\cite{promptir} and AdaIR~\cite{adair} separates the five benchmark degradation settings with \nObsLdaBalAccPromptIR{} and \nObsLdaBalAcc{} balanced accuracy, respectively.
Linear projections on these features can thus suppress individual degradations.
However, because the separating directions emerge arbitrarily during training, a request has no fixed blocks to target beforehand.

Inspired by this observation, we propose a \emph{degradation-aligned feature frame} that keeps the network blind while pre-assigning fixed orthogonal blocks per degradation type.
Drawn once at random and frozen, the frame partitions the skip-connection features at the first two encoder stages into a content region and $K$ orthogonal blocks, one per degradation type.
A request projects out its target blocks before these features feed the decoder and deeper encoder stages.
The network thus serves all $2^K$ requests without a text encoder, classifier, or added parameters.

We enforce this alignment with two losses that guide the network to write each degradation into its designated block.
An \emph{in-block loss} pulls each degradation trace, the feature difference between degraded and clean inputs, into its assigned block, while an \emph{out-of-block loss} keeps clean content outside the frame.
Degradation labels enter only these losses and never the network, keeping inference strictly blind.
Finally, pairing training batches with random requests and their partial-restoration targets trains the network across all subsets with the reconstruction loss alone.
This enables a single forward pass to execute any of the $2^K$ requests, including those for absent degradations.

Our contributions are summarized as follows:
\begin{itemize}
  \item We formalize blind one-to-any IR and introduce an evaluation protocol that scores all $2^K$ requests.
  \item Based on the observation that blind networks separate each degradation linearly in their skip-connection features, we propose a degradation-aligned feature frame in which each request is a parameter-free projection.
  \item We propose two alignment losses that route each degradation into its block and keep clean content out of the frame.
  \item Our method achieves superior performance in both the one-to-any setting, including CCDD-11, and the all-in-one setting.
\end{itemize}

\section{Related Work}
\label{sec:related}

\runin{Blind all-in-one IR.}
AirNet~\cite{airnet} learns degradation representations contrastively, and later methods condition the decoder on learned prompts (PromptIR~\cite{promptir}), modulate frequency components (AdaIR~\cite{adair}), route features through experts (MoCE-IR~\cite{moce-ir}), or calibrate responses with query-specific guidance (QuReC~\cite{qurec}).
Other designs learn degradation ingredients~\cite{idr} or degradation-aware feature spaces~\cite{baryir,dar-net}, add internal degradation classifiers or heads~\cite{hair,cart,abair}, perceive image quality~\cite{perceive-ir}, target adverse weather~\cite{transweather,tkl,wgws-net,gridformer}, or use masked image modeling~\cite{ram,rampp}.
Degradation is also separated from content in feature space for denoising~\cite{nbnet}, hybrid distortions~\cite{fdn}, blind super-resolution~\cite{dasr,faig}, and blind image decomposition, where CBD~\cite{cbd} splits bottleneck channels into components and recombines those retained by a text prompt.
Unlike these methods, our frame fixes one block per degradation type in shallow skip-connection features, keeping the network blind while taking all $2^K$ requests as $K$ bits.

\runin{Non-blind all-in-one IR.}
InstructIR~\cite{instructir}, DFPIR~\cite{dfpir}, and other prompt-guided methods~\cite{uniprocessor,textpromptir,spire,promptfix} extract degradation cues from text, ProRes~\cite{prores} supplies a task-specific visual prompt, and others obtain degradation priors from a separately trained vision-language model or classifier~\cite{daclip,vlu-net,clearair}.
For selective removal, OneRestore~\cite{onerestore} conditions on scene descriptors, CURE~\cite{cure} fine-tunes text-guided networks with partial targets, and agentic systems chain restoration tools under a vision-language model~\cite{autodir,agenticir}.
Closest to our setting, RFIR~\cite{rfir} perceives degradations with its own encoder and removes those specified by a text command, but its commands presuppose which degradations are present.
In contrast, our network receives only the target degradations as $K$ bits rather than text, identifies the present ones autonomously, and is scored across all $2^K$ requests, including those for absent degradations.

\section{Blind One-to-Any Restoration}
\label{sec:oneany}

\subsection{Observation}
\label{sec:obs}
To remove only the degradations specified by a request, a network must first determine which degradations the image contains.
For the request \{\text{noise}\}, for example, it must verify whether noise is present.
Although blind all-in-one IR networks never receive a request, their internal features may already perform this check, much as super-resolution features encode how an input was degraded~\cite{ddr}.
To test this, we record the feature shift that each degradation induces in the first-stage skip-connection features of PromptIR~\cite{promptir} and AdaIR~\cite{adair}, that is, the features of the degraded image minus those of its clean version.
A linear discriminant fitted on training images then predicts, from each shift alone, which degradation caused it among noise at $\sigma = 15, 25$, and $50$, rain, and haze.
On two discriminant axes, the shifts of held-out images form one cluster per degradation, with the three noise levels ordered by strength (\cref{fig:obs}a).
The discriminant achieves \nObsLdaBalAccPromptIR{} and \nObsLdaBalAcc{} balanced accuracy against \nObsChanceFive{} by chance ($n = \nObsNFive$), identifying each type with near-unity recall (\cref{fig:obs}b).
Each benchmark degradation therefore leaves a linearly separable shift in the first-stage features of these networks, but the separating directions are set by training rather than fixed in advance.

\subsection{Problem Formulation}
\label{sec:task}
Since blind networks already distinguish degradations in their features, we formalize the task of executing a request without being told which degradations are present.
Let $\{1, \dots, K\}$ index $K$ degradation types.
An input image $x_P$ contains the degradations in $P \subseteq \{1, \dots, K\}$, and a request $S \subseteq \{1, \dots, K\}$ specifies the degradations to remove.
For $T \subseteq P$, the target $t_{P,T}$ is $x_P$ with the degradations in $T$ removed and those in $P \setminus T$ kept, so $t_{P,\emptyset} = x_P$ and $t_{P,P}$ is the clean image.
A network $f$ performs \emph{blind one-to-any IR} if, for every $P$ and each of the $2^K$ requests,
\begin{equation}
  f(x_P, S) \approx t_{P,\,S \cap P},
  \label{eq:task}
\end{equation}
that is, if it removes the specified degradations that are present and keeps everything else.
Specifying an absent type therefore leaves the target unchanged.
The network receives only $x_P$ and the $K$ bits of $S$, never $P$, and executes each request in one forward pass.
The default request $S = \{1, \dots, K\}$ reduces the task to blind all-in-one IR, and the empty request returns the input.

\subsection{Evaluation Protocol}
\label{sec:protocol}
\begin{figure*}[t]
  \centering
  \includegraphics[width=\linewidth]{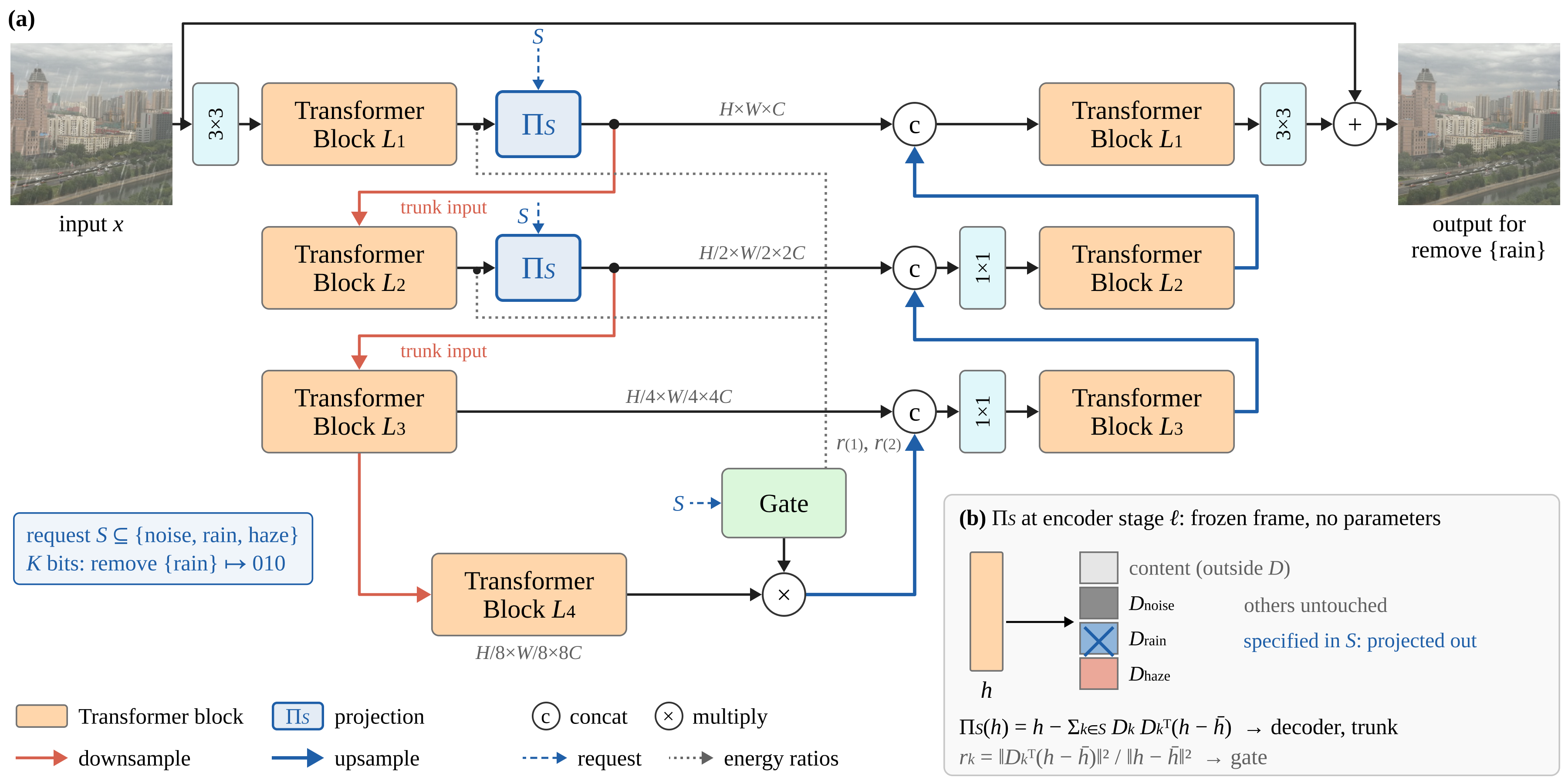}
\caption{Method overview. (a) We place a fixed feature frame on the first two encoder skip connections of Restormer~\cite{restormer} and a gate on its latent. The projection $\Pi_S$ removes the blocks specified by the request $S$, and the projected skip features feed both the decoder and the trunk to the next encoder stage. The gate reads the per-block energy ratios $r$ of the unprojected skip features under the mask of $S$. (b) Drawn at random and frozen, the frame assigns one block per degradation type while clean content lies outside.}
  \label{fig:method}
\end{figure*}
To score this task, we evaluate on 26 one-to-any combinations $(P, T)$, synthesized in the same manner as the training data from 30 held-out scenes and disjoint rain and haze layers, with $K = 3$ for noise, rain, and haze.
For each non-empty $P$, we synthesize the input and its $2^{|P|}$ targets under one shared set of degradation parameters, scoring each combination with the request $S = T$.
A request counts as executed on an image if its output $y = f(x_P, S)$ is closer in PSNR to its intended target than to every other target of the same input by a margin $m$,
\begin{equation}
  \mathrm{PSNR}\big(y, t_{P,T}\big) \;\ge\; \max_{T' \subseteq P,\, T' \neq T} \mathrm{PSNR}\big(y, t_{P,T'}\big) + m.
  \label{eq:ier}
\end{equation}
The margin prevents an output that lies between two targets from counting for either.
The intended-request execution rate (IER) of a combination is the fraction of its images satisfying \cref{eq:ier} at $m = 1$\,dB, and we also report $m = 0.5$ and $2$\,dB.
$\text{IER}_\text{partial}$ averages the IER over the 19 combinations with $T \neq \emptyset$.
A request specifying an absent type is scored by absent invariance, the fraction of outputs whose PSNR to the output of $S \cap P$ is at least 35\,dB, so that all $2^K$ requests are scored.
Because an output that ignores the request is identical across all requests on an input, it can lie closest to at most one non-empty target, which analytically caps $\text{IER}_\text{partial}$ at \nProtCeilIgnore{} for any request-ignoring model.

\section{Proposed Method}
\label{sec:method}
\runin{Overall Pipeline.}
We add a feature frame and a latent gate to Restormer~\cite{restormer}, a U-Net~\cite{unet} of transformer blocks~\cite{transformer}, keeping its blocks unchanged and training it with request exposure (\cref{fig:method}).
The frame fixes the separating directions in advance by partitioning the skip-connection features at the first two encoder stages into content and degradation blocks, so a request removes its specified blocks by projection.
Two alignment losses guide the network to write each degradation into its block, while exposure to all degradation subsets teaches the network every request.

\subsection{Feature Frame}
\label{sec:address}
\runin{Blocks.}
Each of the first two encoder stages carries a frame, a fixed set of orthonormal channel directions grouped into one block per degradation type.
At stage $\ell \in \{1, 2\}$ with $C_\ell$ channels, the frame $D^{(\ell)} = [D^{(\ell)}_1, \dots, D^{(\ell)}_K] \in \mathbb{R}^{C_\ell \times K p_\ell}$, drawn once at random and frozen, forms $K = 3$ blocks of width $p_1 = 10$ and $p_2 = 16$.

\runin{Projection.}
Given a skip-connection feature $h$ at stage $\ell$ with spatial mean $\bar h$, a request $S$ removes the component of $h - \bar h$ that lies in its specified blocks,
\begin{equation}
  \Pi_S(h) = h - \sum_{k \in S} D^{(\ell)}_k {D^{(\ell)}_k}^{\top} \big(h - \bar h\big).
  \label{eq:proj}
\end{equation}
The empty request leaves $h$ unchanged, whereas the default request removes all $K$ blocks.
Because the frame is orthonormal, removing one block leaves the other blocks untouched and the projections commute, so each of the $2^K$ requests defines a single parameter-free operator specified by $K$ bits, independent of removal order.

\runin{Trunk.}
The projection must also reach the trunk, the path from each encoder stage to the next.
In a network of the same family whose trunk receives unprojected features, feeding it projected features during inference lowers restoration by \nObsTrunkCostDnFifty--\nObsTrunkCostRain\,dB, indicating that the trunk carries degradations deeper.
We therefore feed the projected skip features to the trunk in training and inference.

\runin{Latent gate.}
Because projecting the trunk removes degradations early, deeper layers no longer observe the initial strength of each degradation.
A lightweight gate passes this strength to the latent, scaling it by $1 + \alpha \tanh(\mathrm{MLP}(r))$, where $r$ is the per-block energy ratio of the unprojected skip features under the request mask.

\subsection{Alignment Losses}
\label{sec:objective}
\begin{figure}[t]
  \centering
  \begin{tikzpicture}[inner sep=0pt, outer sep=0pt, font=\footnotesize]
    \pgfmathsetlengthmacro{\pw}{0.40\linewidth}
    \pgfmathsetlengthmacro{\ph}{0.63285*\pw}
    \foreach \k/\x in {before/0, after/1} {
      \node[anchor=north west] (\k) at ({\x*(\pw+0.02\linewidth)},0) {\includegraphics[width=\pw]{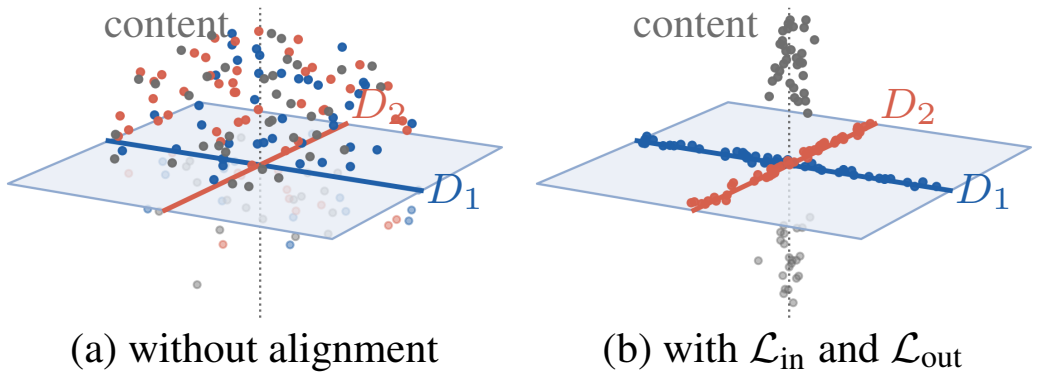}};
    }
    \foreach \k in {before, after} {
      \node[anchor=west, text=figblue] at ($(\k.north west)!0.84!(\k.north east) + (0,-0.59*\ph)$) {$D_1$};
      \node[anchor=south west, text=figred] at ($(\k.north west)!0.69!(\k.north east) + (0,-0.38*\ph)$) {$D_2$};
      \node[anchor=east, text=figgray] at ($(\k.north west)!0.45!(\k.north east) + (0,-0.07*\ph)$) {content};
    }
    \node[anchor=north] at ($(before.south)+(0,-2pt)$) {(a) without alignment};
    \node[anchor=north] at ($(after.south)+(0,-2pt)$) {(b) with $\mathcal{L}_\text{in}$ and $\mathcal{L}_\text{out}$};
  \end{tikzpicture}
  \caption{Alignment at an encoder skip connection, where a frozen frame (plane) holds one block per degradation (lines). (a) Without alignment, traces and clean content scatter. (b) $\mathcal{L}_\text{in}$ pulls each trace onto its block, while $\mathcal{L}_\text{out}$ keeps clean content off the frame.}
  \label{fig:loss}
\end{figure}

Because the frame is frozen, the network must learn to write each degradation into its designated block.
On standard training batches, which carry the default request, we add two alignment losses at the first two encoder stages to the reconstruction loss.
Let $\Delta$ denote the mean-centered trace, the skip-connection feature of a training image with degradation type $k$ minus that of its clean version, and let $c$ denote the mean-centered skip-connection feature of the clean image.
The in-block loss $\mathcal{L}_\text{in}$ pulls the trace into block $k$ (\cref{fig:loss}), while the out-of-block loss $\mathcal{L}_\text{out}$ keeps clean content out of the frame,
\begin{equation}
  \mathcal{L}_\text{in} = 1 - \frac{\|{D_k}^{\top}\Delta\|^2}{\|\Delta\|^2}, \qquad
  \mathcal{L}_\text{out} = \frac{\|D^{\top} c\|^2}{\|c\|^2}.
  \label{eq:loss}
\end{equation}
These batches minimize $\mathcal{L}_{1} + 0.1\,\mathcal{L}_\text{in} + 0.1\,\mathcal{L}_\text{out} + 0.1\,\mathcal{L}_\text{FFT}$, where $\mathcal{L}_1$ and $\mathcal{L}_\text{FFT}$ denote the spatial and frequency $\ell_1$ reconstruction losses.
The degradation type enters only these losses and is never fed to the network.

\subsection{Request Exposure}
\label{sec:train}
Because standard batches train only the default request, the network must also be exposed to partial requests.
In ten percent of the training batches, we therefore replace the standard step with a request pass trained with the reconstruction loss alone.
In half of these passes, we sample the present degradations $P$ and a request $S$, synthesizing the input from $P$ and the target retaining $P \setminus S$ under shared degradation parameters so that every request of the one-to-any combinations is seen in training.
In the remaining half, the request is single-type, empty, or full removal.

\suppressfloats[t]
\begin{table}[t]
  \centering
  \caption{Request execution on the three-task one-to-any combinations. $\text{IER}_\text{partial}$ at margins of 0.5, 1, and 2\,dB, IER at 1\,dB by the number of present degradations $|P|$, and absent invariance (abs.). \textsuperscript{c}\,Analytical ceiling for any request-ignoring output. Best in bold.}
  \label{tab:grid}
  \footnotesize
  \setlength{\tabcolsep}{2.2pt}
  \begin{tabular}{@{}l ccc ccc c@{}}
    \toprule
    & \multicolumn{3}{c}{IER$_\text{partial}$} & \multicolumn{3}{c}{IER by $|P|$} & \\
    \cmidrule(lr){2-4}\cmidrule(lr){5-7}
    Model & 0.5 & 1 & 2 & 1 & 2 & 3 & abs. \\
    \midrule
    Ignoring\textsuperscript{c} & \nProtCeilIgnore & \nProtCeilIgnore & \nProtCeilIgnore & -- & -- & -- & -- \\
    \midrule
    No exposure & \nAttribNoExpHalf & \nAttribNoExpOne & \nAttribNoExpTwo & \nCapNoExpLayerOne & \nCapNoExpLayerTwo & \nCapNoExpLayerThree & \nCapNoExpAbsent \\
    Ours & \best{\nAttribOursHalf} & \best{\nAttribOursOne} & \best{\nAttribOursTwo} & \best{\nCapOursLayerOne} & \best{\nCapOursLayerTwo} & \best{\nCapOursLayerThree} & \best{\nCapOursAbsent} \\
    \bottomrule
  \end{tabular}
\end{table}

\section{Experiments}
\label{sec:exp}

\subsection{Setup}
\label{sec:setup}
\runin{Settings.}
We evaluate our network in two settings, each trained strictly on the datasets of the methods it is compared against.
The one-to-any setting follows OneRestore~\cite{onerestore} and CURE~\cite{cure} on CCDD-11, which combines low light, haze, rain, and snow ($K = 4$) into eleven single or composite degradations and provides partial targets for selective removal.
The all-in-one setting follows AdaIR~\cite{adair} across three tasks ($K = 3$): denoising on BSD400~\cite{bsd} and WED~\cite{wed} with Gaussian noise at $\sigma \in \{15, 25, 50\}$ tested on BSD68~\cite{bsd}, deraining on Rain100L~\cite{jorder}, and dehazing on RESIDE-OTS tested on SOTS~\cite{reside}.
A five-task variant adds motion deblurring on GoPro~\cite{gopro} and low-light enhancement on LOL~\cite{lol}.
In each setting, a single model is trained on the union of the training sets and evaluated with PSNR~\cite{psnr} and SSIM~\cite{ssim} on RGB channels.
We test the three-task model across every request on the one-to-any combinations and with the default request on the standard benchmark, and the CCDD-11 model across every request against its partial targets.

\begin{table*}[t]
  \centering
    \caption{Quantitative results on CCDD-11~\cite{cure} (PSNR, dB). $^{\dagger}$\,Low + haze + rain and low + haze + snow, averaged. Delow denotes low-light enhancement, and the second header row gives the form of the request. Identity is the PSNR to the input, absent type is the share at 35\,dB or higher to the output without that type, and kept types is the classifier accuracy. OneRestore~\cite{onerestore} and CURE~\cite{cure} values are as reported. Best in bold.}
  \label{tab:cure}
  \small
  \setlength{\tabcolsep}{3.2pt}
  \begin{tabular}{@{}cc ccc|c ccc@{}}
    \toprule
    Degradation & Task & OneRestore & CURE & Ours & Task & OneRestore & CURE & Ours \\
    \textit{Request} & & \textit{text enc.} & \textit{text enc.} & \textit{$K$ bits} & & \textit{text enc.} & \textit{text enc.} & \textit{$K$ bits} \\
    \midrule
    All eleven & Remove all & \nCureFullOneRestore & \nCureFullCure & \best{\nCureFullOurs} & & & & \\
    \midrule
    Low + haze & Delow & \nCureSelLowHazeFirstOneRestore & \nCureSelLowHazeFirstCure & \best{\nCureSelLowHazeFirstOurs} & Dehaze & \nCureSelLowHazeSecondOneRestore & \best{\nCureSelLowHazeSecondCure} & \nCureSelLowHazeSecondOurs \\
    Low + rain & Delow & \nCureSelLowRainFirstOneRestore & \nCureSelLowRainFirstCure & \best{\nCureSelLowRainFirstOurs} & Derain & \nCureSelLowRainSecondOneRestore & \nCureSelLowRainSecondCure & \best{\nCureSelLowRainSecondOurs} \\
    Low + snow & Delow & \nCureSelLowSnowFirstOneRestore & \nCureSelLowSnowFirstCure & \best{\nCureSelLowSnowFirstOurs} & Desnow & \nCureSelLowSnowSecondOneRestore & \nCureSelLowSnowSecondCure & \best{\nCureSelLowSnowSecondOurs} \\
    Haze + rain & Dehaze & \nCureSelHazeRainFirstOneRestore & \nCureSelHazeRainFirstCure & \best{\nCureSelHazeRainFirstOurs} & Derain & \nCureSelHazeRainSecondOneRestore & \nCureSelHazeRainSecondCure & \best{\nCureSelHazeRainSecondOurs} \\
    Haze + snow & Dehaze & \nCureSelHazeSnowFirstOneRestore & \nCureSelHazeSnowFirstCure & \best{\nCureSelHazeSnowFirstOurs} & Desnow & \nCureSelHazeSnowSecondOneRestore & \nCureSelHazeSnowSecondCure & \best{\nCureSelHazeSnowSecondOurs} \\
    Average & -- & \nCureSelAvgFirstOneRestore & \nCureSelAvgFirstCure & \best{\nCureSelAvgFirstOurs} & -- & \nCureSelAvgSecondOneRestore & \nCureSelAvgSecondCure & \best{\nCureSelAvgSecondOurs} \\
    \midrule
    All three$^{\dagger}$ & Remove two & \nCureTriDoubleOneRestore & \nCureTriDoubleCure & \best{\nCureTriDoubleOurs} & Remove one & \nCureTriSingleOneRestore & \nCureTriSingleCure & \best{\nCureTriSingleOurs} \\
    \midrule
    Empty request & Identity & \nCureIdOneRestore & \best{\nCureIdCure} & \nCureIdOurs & Absent type (\%) & -- & -- & \nCureAbsentOurs \\
    Kept types & Accuracy (\%) & \nCureKeptOneRestore & \best{\nCureKeptCure} & \nCureKeptOurs & & & & \\
    \bottomrule
  \end{tabular}
  \vspace{0.6em}
  \begin{tikzpicture}[inner sep=0pt, outer sep=0pt, font=\footnotesize]
    \pgfmathsetlengthmacro{\pw}{0.106\linewidth}
    \pgfmathsetlengthmacro{\pg}{0.003\linewidth}
    \pgfmathsetlengthmacro{\mg}{0.012\linewidth}
    \pgfmathsetlengthmacro{\cb}{0.045\linewidth}
    \pgfmathsetlengthmacro{\xgt}{\pw+\mg+3*(2*\pw+\pg+\mg)-\mg+\cb}
    \foreach \r/\lab/\mx in {0/{$S = \{\text{rain}\}$}/\nCapvisResMaxRain, 1/{$S = \{\text{snow}\}$}/\nCapvisResMaxSnow, 2/{$S = \{\text{low}\}$}/\nCapvisResMaxLow} {
      \pgfmathsetlengthmacro{\yy}{-\r*(\pw+\pg)}
      \node[anchor=north west] at (0, \yy) {\includegraphics[width=\pw]{figures/capvis/row\r_input.png}};
      \foreach \k/\c in {onerestore/0, cure/1, ours/2} {
        \pgfmathsetlengthmacro{\xx}{\pw+\mg+\c*(2*\pw+\pg+\mg)}
        \node[anchor=north west] at (\xx, \yy) {\includegraphics[width=\pw]{figures/capvis/row\r_\k.png}};
        \node[anchor=north west] at ({\xx+\pw+\pg}, \yy) {\includegraphics[width=\pw]{figures/capvis/row\r_\k_res.png}};
      }
      \pgfmathsetlengthmacro{\bx}{\pw+\mg+3*(2*\pw+\pg+\mg)-\mg+2pt}
      \pgfmathsetlengthmacro{\bh}{0.86*\pw}
      \node[anchor=north west] at (\bx, {\yy-0.07*\pw}) {\includegraphics[width=0.010\linewidth, height=\bh]{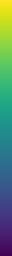}};
      \node[anchor=north west, font=\tiny] at ({\bx+0.010\linewidth+1.5pt}, {\yy-0.07*\pw}) {\mx};
      \node[anchor=south west, font=\tiny] at ({\bx+0.010\linewidth+1.5pt}, {\yy-(0.07+0.86)*\pw}) {0};
      \node[anchor=north west] at (\xgt, \yy) {\includegraphics[width=\pw]{figures/capvis/row\r_target.png}};
      \node[rotate=90, anchor=south, font=\scriptsize] at ({-0.25em}, {\yy-0.5*\pw}) {\lab};
    }
    \node[anchor=base, text height=1.6ex, text depth=0.4ex] at ({0.5*\pw}, 4pt) {Input};
    \foreach \c/\h in {0/{OneRestore~\cite{onerestore}}, 1/{CURE~\cite{cure}}, 2/{Ours}} {
      \node[anchor=base, text height=1.6ex, text depth=0.4ex] at ({\pw+\mg+\c*(2*\pw+\pg+\mg)+\pw+0.5*\pg}, 4pt) {\h};
    }
    \node[anchor=base, text height=1.6ex, text depth=0.4ex] at ({\xgt+0.5*\pw}, 4pt) {GT};
  \end{tikzpicture}
  \captionof{figure}{Selective removal on CCDD-11 (crops), with haze + rain, low light + snow, and low light + haze from top to bottom. OneRestore and CURE receive the removed type as text, whereas ours receives it as the request $S$. The GT removes only that type and keeps the other. Each output is followed by its error map, the absolute difference to the GT on one scale per scene, with the color bar in 8-bit intensity.}
  \label{fig:capability-vis}
\end{table*}
\begin{table*}[t]
  \centering
  \caption{All-in-one restoration on three tasks (PSNR/SSIM). ``Ours'' uses the default request. $^{\ast}$\,Receives the degradation type as text. \ddag\,Trains dehazing on the full OTS set instead of the 72{,}135-image subset. Other values as reported. Best PSNR in bold, second underlined.}
  \label{tab:std}
  \small
  \setlength{\tabcolsep}{3.6pt}
  \begin{tabular}{@{}l cccccc@{}}
    \toprule
    & \multicolumn{3}{c}{Denoise (BSD68)} & Derain & Dehaze & \\
    \cmidrule(lr){2-4}\cmidrule(lr){5-5}\cmidrule(lr){6-6}
    Method & $\sigma=15$ & $\sigma=25$ & $\sigma=50$ & Rain100L & SOTS & Average \\
    \midrule
    \multicolumn{7}{@{}l}{\textit{General restoration}} \\
    BRDNet~\cite{brdnet} & \nStdPubBRDNetDnFifteenP/\nStdPubBRDNetDnFifteenS{} & \nStdPubBRDNetDnTwentyFiveP/\nStdPubBRDNetDnTwentyFiveS{} & \nStdPubBRDNetDnFiftyP/\nStdPubBRDNetDnFiftyS{} & \nStdPubBRDNetRainP/\nStdPubBRDNetRainS{} & \nStdPubBRDNetHazeP/\nStdPubBRDNetHazeS{} & \nStdPubBRDNetAvgP/\nStdPubBRDNetAvgS \\
    LPNet~\cite{lpnet} & \nStdPubLPNetDnFifteenP/\nStdPubLPNetDnFifteenS{} & \nStdPubLPNetDnTwentyFiveP/\nStdPubLPNetDnTwentyFiveS{} & \nStdPubLPNetDnFiftyP/\nStdPubLPNetDnFiftyS{} & \nStdPubLPNetRainP/\nStdPubLPNetRainS{} & \nStdPubLPNetHazeP/\nStdPubLPNetHazeS{} & \nStdPubLPNetAvgP/\nStdPubLPNetAvgS \\
    FDGAN~\cite{fdgan} & \nStdPubFDGANDnFifteenP/\nStdPubFDGANDnFifteenS{} & \nStdPubFDGANDnTwentyFiveP/\nStdPubFDGANDnTwentyFiveS{} & \nStdPubFDGANDnFiftyP/\nStdPubFDGANDnFiftyS{} & \nStdPubFDGANRainP/\nStdPubFDGANRainS{} & \nStdPubFDGANHazeP/\nStdPubFDGANHazeS{} & \nStdPubFDGANAvgP/\nStdPubFDGANAvgS \\
    MPRNet~\cite{mprnet} & \nStdPubMPRNetDnFifteenP/\nStdPubMPRNetDnFifteenS{} & \nStdPubMPRNetDnTwentyFiveP/\nStdPubMPRNetDnTwentyFiveS{} & \nStdPubMPRNetDnFiftyP/\nStdPubMPRNetDnFiftyS{} & \nStdPubMPRNetRainP/\nStdPubMPRNetRainS{} & \nStdPubMPRNetHazeP/\nStdPubMPRNetHazeS{} & \nStdPubMPRNetAvgP/\nStdPubMPRNetAvgS \\
    \midrule
    \multicolumn{7}{@{}l}{\textit{All-in-one}} \\
    DL~\cite{dl} & \nStdPubDLDnFifteenP/\nStdPubDLDnFifteenS{} & \nStdPubDLDnTwentyFiveP/\nStdPubDLDnTwentyFiveS{} & \nStdPubDLDnFiftyP/\nStdPubDLDnFiftyS{} & \nStdPubDLRainP/\nStdPubDLRainS{} & \nStdPubDLHazeP/\nStdPubDLHazeS{} & \nStdPubDLAvgP/\nStdPubDLAvgS \\
    AirNet~\cite{airnet} & \nStdPubAirNetDnFifteenP/\nStdPubAirNetDnFifteenS{} & \nStdPubAirNetDnTwentyFiveP/\nStdPubAirNetDnTwentyFiveS{} & \nStdPubAirNetDnFiftyP/\nStdPubAirNetDnFiftyS{} & \nStdPubAirNetRainP/\nStdPubAirNetRainS{} & \nStdPubAirNetHazeP/\nStdPubAirNetHazeS{} & \nStdPubAirNetAvgP/\nStdPubAirNetAvgS \\
    PromptIR~\cite{promptir} & \nStdPubPromptIRDnFifteenP/\nStdPubPromptIRDnFifteenS{} & \nStdPubPromptIRDnTwentyFiveP/\nStdPubPromptIRDnTwentyFiveS{} & \nStdPubPromptIRDnFiftyP/\nStdPubPromptIRDnFiftyS{} & \nStdPubPromptIRRainP/\nStdPubPromptIRRainS{} & \nStdPubPromptIRHazeP/\nStdPubPromptIRHazeS{} & \nStdPubPromptIRAvgP/\nStdPubPromptIRAvgS \\
    InstructIR~\cite{instructir}$^{\ast}$ & \nStdPubInstructIRDnFifteenP/\nStdPubInstructIRDnFifteenS{} & \nStdPubInstructIRDnTwentyFiveP/\nStdPubInstructIRDnTwentyFiveS{} & \second{\nStdPubInstructIRDnFiftyP}/\nStdPubInstructIRDnFiftyS{} & \nStdPubInstructIRRainP/\nStdPubInstructIRRainS{} & \nStdPubInstructIRHazeP/\nStdPubInstructIRHazeS{} & \nStdPubInstructIRAvgP/\nStdPubInstructIRAvgS \\
    AdaIR~\cite{adair}       & \nStdPubAdaIRDnFifteenP/\nStdPubAdaIRDnFifteenS{} & \nStdPubAdaIRDnTwentyFiveP/\nStdPubAdaIRDnTwentyFiveS{} & \nStdPubAdaIRDnFiftyP/\nStdPubAdaIRDnFiftyS{} & \nStdPubAdaIRRainP/\nStdPubAdaIRRainS{} & \nStdPubAdaIRHazeP/\nStdPubAdaIRHazeS{} & \nStdPubAdaIRAvgP/\nStdPubAdaIRAvgS \\
    MoCE-IR~\cite{moce-ir} & \nStdPubMoCEIRDnFifteenP/\nStdPubMoCEIRDnFifteenS{} & \nStdPubMoCEIRDnTwentyFiveP/\nStdPubMoCEIRDnTwentyFiveS{} & \nStdPubMoCEIRDnFiftyP/\nStdPubMoCEIRDnFiftyS{} & \nStdPubMoCEIRRainP/\nStdPubMoCEIRRainS{} & \nStdPubMoCEIRHazeP/\nStdPubMoCEIRHazeS{} & \nStdPubMoCEIRAvgP/\nStdPubMoCEIRAvgS \\
    DFPIR~\cite{dfpir}$^{\ast}$ & \nStdPubDFPIRDnFifteenP/\nStdPubDFPIRDnFifteenS{} & \nStdPubDFPIRDnTwentyFiveP/\nStdPubDFPIRDnTwentyFiveS{} & \nStdPubDFPIRDnFiftyP/\nStdPubDFPIRDnFiftyS{} & \nStdPubDFPIRRainP/\nStdPubDFPIRRainS{} & \nStdPubDFPIRHazeP/\nStdPubDFPIRHazeS{} & \nStdPubDFPIRAvgP/\nStdPubDFPIRAvgS \\
    QuReC~\cite{qurec}\ddag & \best{\nStdPubQuReCDnFifteenP}/\nStdPubQuReCDnFifteenS{} & \best{\nStdPubQuReCDnTwentyFiveP}/\nStdPubQuReCDnTwentyFiveS{} & \best{\nStdPubQuReCDnFiftyP}/\nStdPubQuReCDnFiftyS{} & \second{\nStdPubQuReCRainP}/\nStdPubQuReCRainS{} & \best{\nStdPubQuReCHazeP}/\nStdPubQuReCHazeS{} & \best{\nStdPubQuReCAvgP}/\nStdPubQuReCAvgS \\
    \midrule
    Ours                         & \second{\nStdOursDnFifteenP}/\nStdOursDnFifteenS{} & \second{\nStdOursDnTwentyFiveP}/\nStdOursDnTwentyFiveS{} & \nStdOursDnFiftyP/\nStdOursDnFiftyS{} & \best{\nStdOursRainP}/\nStdOursRainS{} & \second{\nStdOursHazeP}/\nStdOursHazeS{} & \second{\nStdOursAvgP}/\nStdOursAvgS \\
    \bottomrule
  \end{tabular}
  \vspace{0.6em}
  \begin{tikzpicture}[inner sep=0pt, outer sep=0pt, font=\scriptsize]
    \pgfmathsetlengthmacro{\qw}{0.080\linewidth}
    \pgfmathsetlengthmacro{\pg}{0.003\linewidth}
    \pgfmathsetlengthmacro{\mg}{0.010\linewidth}
    \pgfmathsetlengthmacro{\cb}{0.040\linewidth}
    \pgfmathsetlengthmacro{\xgt}{\qw+\mg+4*(2*\qw+\pg+\mg)-\mg+\cb}
    \foreach \r/\lab/\mx in {0/{Rain100L}/\nAioResMaxRain, 1/{SOTS}/\nAioResMaxHaze} {
      \pgfmathsetlengthmacro{\yy}{-\r*(\qw+\pg)}
      \node[anchor=north west] at (0, \yy) {\includegraphics[width=\qw]{figures/stdvis/AIO\r_input.png}};
      \foreach \k/\c in {promptir/0, adair/1, moceir/2, ours/3} {
        \pgfmathsetlengthmacro{\xx}{\qw+\mg+\c*(2*\qw+\pg+\mg)}
        \node[anchor=north west] at (\xx, \yy) {\includegraphics[width=\qw]{figures/stdvis/AIO\r_\k.png}};
        \node[anchor=north west] at ({\xx+\qw+\pg}, \yy) {\includegraphics[width=\qw]{figures/stdvis/AIO\r_\k_err.png}};
      }
      \pgfmathsetlengthmacro{\bx}{\qw+\mg+4*(2*\qw+\pg+\mg)-\mg+2pt}
      \pgfmathsetlengthmacro{\bh}{0.80*\qw}
      \node[anchor=north west] at (\bx, {\yy-0.10*\qw}) {\includegraphics[width=0.010\linewidth, height=\bh]{figures/viridis_bar.png}};
      \node[anchor=north west, font=\tiny] at ({\bx+0.010\linewidth+1.5pt}, {\yy-0.10*\qw}) {\mx};
      \node[anchor=south west, font=\tiny] at ({\bx+0.010\linewidth+1.5pt}, {\yy-(0.10+0.80)*\qw}) {0};
      \node[anchor=north west] at (\xgt, \yy) {\includegraphics[width=\qw]{figures/stdvis/AIO\r_gt.png}};
      \node[rotate=90, anchor=south] at ({-2pt}, {\yy-0.5*\qw}) {\lab};
    }
    \node[anchor=base, text height=1.6ex, text depth=0.4ex] at ({0.5*\qw}, 4pt) {Input};
    \foreach \c/\h in {0/{PromptIR~\cite{promptir}}, 1/{AdaIR~\cite{adair}}, 2/{MoCE-IR~\cite{moce-ir}}, 3/{Ours}} {
      \node[anchor=base, text height=1.6ex, text depth=0.4ex] at ({\qw+\mg+\c*(2*\qw+\pg+\mg)+\qw+0.5*\pg}, 4pt) {\h};
    }
    \node[anchor=base, text height=1.6ex, text depth=0.4ex] at ({\xgt+0.5*\qw}, 4pt) {GT};
    \draw[figgray, thin] (-12pt, 0) -- (-12pt, {-2*\qw-\pg});
    \node[rotate=90, anchor=south, font=\scriptsize\itshape] at (-14pt, {-\qw-0.5*\pg}) {All-in-one};
    \pgfmathsetlengthmacro{\yb}{2*\qw+\pg+18pt}
    \begin{scope}[shift={(0,-\yb)}]
      \pgfmathsetlengthmacro{\pw}{0.122\linewidth}
      \pgfmathsetlengthmacro{\gp}{0.004\linewidth}
      \pgfmathsetlengthmacro{\rh}{\pw+12pt}
      \node[anchor=north west] (NRinput) at ({0*(\pw+\gp)},{-0*\rh}) {\includegraphics[width=\pw]{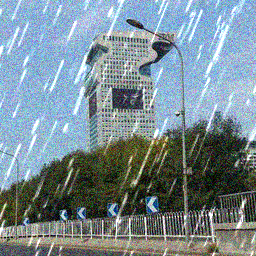}};
      \node[anchor=north west] (NRpromptir) at ({1*(\pw+\gp)},{-0*\rh}) {\includegraphics[width=\pw]{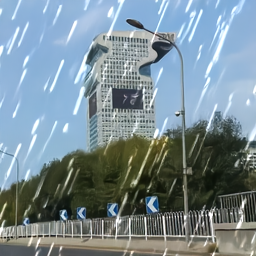}};
      \node[anchor=north west] (NRadair) at ({2*(\pw+\gp)},{-0*\rh}) {\includegraphics[width=\pw]{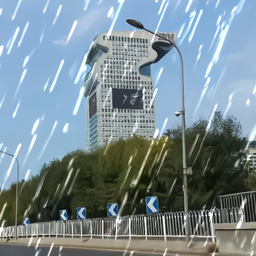}};
      \node[anchor=north west] (NRmoceir) at ({3*(\pw+\gp)},{-0*\rh}) {\includegraphics[width=\pw]{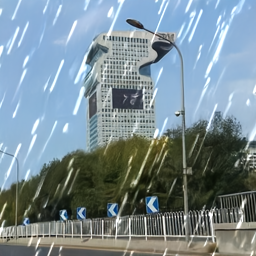}};
      \node[anchor=north west] (NRra) at ({4*(\pw+\gp)+0.012\linewidth},{-0*\rh}) {\includegraphics[width=\pw]{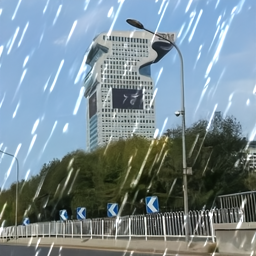}};
      \node[anchor=north west] (NRrb) at ({5*(\pw+\gp)+0.012\linewidth},{-0*\rh}) {\includegraphics[width=\pw]{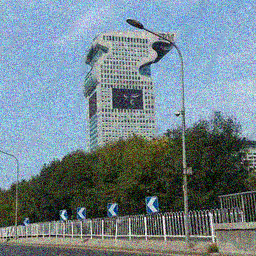}};
      \node[anchor=north west] (NRrab) at ({6*(\pw+\gp)+0.012\linewidth},{-0*\rh}) {\includegraphics[width=\pw]{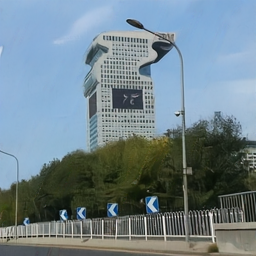}};
      \node[anchor=south, rotate=90] at ($(NRinput.west)+(-2pt,0)$) {noise + rain};
      \node[anchor=south, text=figblue] at ($(NRra.north)+(0,1.5pt)$) {remove \{noise\}\strut};
      \node[anchor=south, text=figblue] at ($(NRrb.north)+(0,1.5pt)$) {remove \{rain\}\strut};
      \node[anchor=south, text=figblue] at ($(NRrab.north)+(0,1.5pt)$) {remove \{noise, rain\}\strut};
      \node[anchor=north west] (NHinput) at ({0*(\pw+\gp)},{-1*\rh}) {\includegraphics[width=\pw]{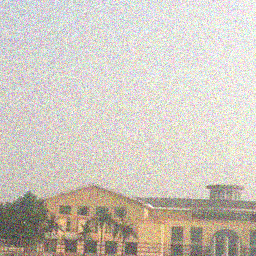}};
      \node[anchor=north west] (NHpromptir) at ({1*(\pw+\gp)},{-1*\rh}) {\includegraphics[width=\pw]{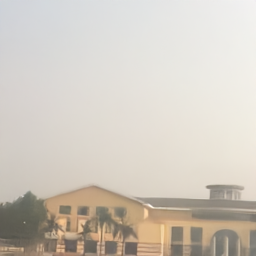}};
      \node[anchor=north west] (NHadair) at ({2*(\pw+\gp)},{-1*\rh}) {\includegraphics[width=\pw]{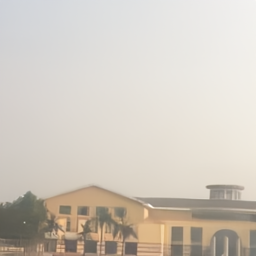}};
      \node[anchor=north west] (NHmoceir) at ({3*(\pw+\gp)},{-1*\rh}) {\includegraphics[width=\pw]{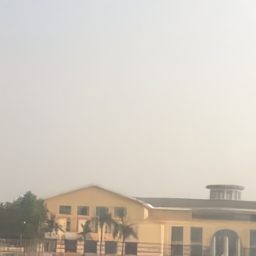}};
      \node[anchor=north west] (NHra) at ({4*(\pw+\gp)+0.012\linewidth},{-1*\rh}) {\includegraphics[width=\pw]{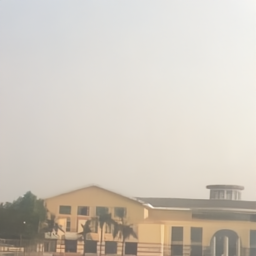}};
      \node[anchor=north west] (NHrb) at ({5*(\pw+\gp)+0.012\linewidth},{-1*\rh}) {\includegraphics[width=\pw]{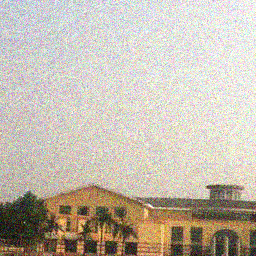}};
      \node[anchor=north west] (NHrab) at ({6*(\pw+\gp)+0.012\linewidth},{-1*\rh}) {\includegraphics[width=\pw]{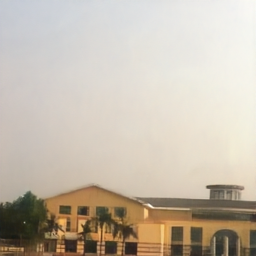}};
      \node[anchor=south, rotate=90] at ($(NHinput.west)+(-2pt,0)$) {noise + haze};
      \node[anchor=south, text=figblue] at ($(NHra.north)+(0,1.5pt)$) {remove \{noise\}\strut};
      \node[anchor=south, text=figblue] at ($(NHrb.north)+(0,1.5pt)$) {remove \{haze\}\strut};
      \node[anchor=south, text=figblue] at ($(NHrab.north)+(0,1.5pt)$) {remove \{noise, haze\}\strut};
      \node[anchor=south] at ($(NRinput.north)+(0,1.5pt)$) {Input\strut};
      \node[anchor=south] at ($(NRpromptir.north)+(0,1.5pt)$) {PromptIR~\cite{promptir}\strut};
      \node[anchor=south] at ($(NRadair.north)+(0,1.5pt)$) {AdaIR~\cite{adair}\strut};
      \node[anchor=south] at ($(NRmoceir.north)+(0,1.5pt)$) {MoCE-IR~\cite{moce-ir}\strut};
      \draw[decorate, decoration={brace, mirror, amplitude=3pt}, figblue] ($(NHra.south west)+(0,-3pt)$) -- ($(NHrab.south east)+(0,-3pt)$) node[midway, below=5pt, text=figblue] {ours: one network, one forward pass per request};
      \draw[figgray, densely dashed, thin] ($(NRmoceir.north east)!0.5!(NRra.north west)+(0,9pt)$) -- ($(NHmoceir.south east)!0.5!(NHra.south west)$);
      \draw[figgray, thin] (-12pt, 0) -- (-12pt, {-\pw-\rh});
      \node[rotate=90, anchor=south, font=\scriptsize\itshape] at (-14pt, {-0.5*(\pw+\rh)}) {One-to-any};
    \end{scope}
  \end{tikzpicture}
  \captionof{figure}{Qualitative comparison of blind methods and ours across the three tasks. Top: single-degradation test images under the default request, each output followed by its error map (absolute difference to the GT in 8-bit intensity, one shared scale per image). Bottom: composite inputs from the one-to-any combinations, with one output per input for existing blind methods and one per request for ours.}
  \label{fig:std-vis}
\end{table*}

\runin{Implementation.}
We train the network end-to-end from random initialization for 200 epochs using AdamW.
Further implementation and protocol details are provided in \cref{sec:supp-impl}.
On CCDD-11, we run every request on overlapping $128 \times 128$ tiles, the training crop size, with a 96-pixel stride and linear blending.
All trained variants share the backbone, data, objective, optimizer, and schedule, while the control without request exposure omits the composite partial-target passes.

\subsection{One-to-Any Results}
\label{sec:o2a}
\runin{One-to-any combinations.}\label{sec:capability}
On the 26 one-to-any combinations, our network reliably executes selective removal requests that conventional blind methods cannot accept (\cref{tab:grid}).
Specifically, $\text{IER}_\text{partial}$ rises from \nAttribNoExpOne{} for the control without request exposure, close to the \nProtCeilIgnore{} ceiling of a request-ignoring output, to \nAttribOursOne{} for our network (95\% CI [\nCapOursCiLo, \nCapOursCiHi]).
Absent invariance simultaneously rises from \nCapNoExpAbsent{} to \nCapOursAbsent.
We also measure PSNR directly against the partial targets.
When removing one of two co-occurring degradations, our network reaches \nSelOursAvgFirst{} and \nSelOursAvgSecond\,dB on average for the first and second types in the order noise, rain, and haze, far exceeding \nSelNoExpAvgFirst{} and \nSelNoExpAvgSecond\,dB for the control (full tables and interpolation in \cref{sec:supp-grid}).

\runin{Composition order.}
During training, composite images are synthesized in one fixed degradation order.
To test whether execution depends on this order, we re-synthesize the test images across all alternative orders with the same parameters and seeds, yielding three new image sets since additive rain and noise commute.
Across all three sets, $\text{IER}_\text{partial}$ does not drop (\nCapOrderA, \nCapOrderB, and \nCapOrderC{} vs.\ \nAttribOursOne).

\runin{Comparison on CCDD-11.}
On CCDD-11, where OneRestore and CURE receive the degradation types as text, our network with $K$-bit requests leads on average in both full and selective removal (\cref{tab:cure}).
Our evaluation of their released checkpoints reproduces their reported full-removal results within \nCureGateMaxDiff\,dB.
With the default request, our network reaches \nCureFullOurs\,dB averaged over the eleven degradations, outperforming OneRestore (\nCureFullOneRestore\,dB) and CURE (\nCureFullCure\,dB).
When one of two degradations is removed, our network reaches \nCureSelAvgFirstOurs{} and \nCureSelAvgSecondOurs\,dB on average for the first and second types in the order low light, haze, rain, and snow, surpassing \nCureSelAvgFirstCure{} and \nCureSelAvgSecondCure\,dB for CURE.
With all three present, removing two or one reaches \nCureTriDoubleOurs{} and \nCureTriSingleOurs\,dB, against \nCureTriDoubleCure{} and \nCureTriSingleCure\,dB for CURE.
Furthermore, the empty request maintains \nCureIdOurs\,dB PSNR to the input, and requests specifying an absent type match the same request without that type at \nCureAbsentThr\,dB or higher on \nCureAbsentOurs\% of the images.
The released degradation classifier of OneRestore recognizes the kept types in \nCureKeptOurs\% of our selective outputs.
As illustrated in \cref{fig:capability-vis}, our network removes the specified degradation and preserves the other in close agreement with the GT, leaving the smallest error across all three scenes.

\subsection{All-in-One Results}
\label{sec:std}
\runin{Default request.}
With the default request, the same weights that execute the one-to-any combinations also achieve superior performance on the standard all-in-one benchmark (\cref{tab:std}).
Our network reaches \nStdOursDnFifteenP{} / \nStdOursDnTwentyFiveP{} / \nStdOursDnFiftyP{} / \nStdOursRainP{} / \nStdOursHazeP\,dB (mean \nStdOursAvgP\,dB), surpassing MoCE-IR (\nStdPubMoCEIRAvgP\,dB), AdaIR (\nStdPubAdaIRAvgP\,dB), and text-guided DFPIR (\nStdPubDFPIRAvgP\,dB).
It ranks first on Rain100L and second on average to QuReC (\nStdPubQuReCAvgP\,dB), whose released code trains dehazing on the full OTS set rather than the 72{,}135-image subset used by the other methods.
Excluding SOTS, our mean PSNR is the highest (\nStdOursNoHazeAvgP\,dB vs.\ \nStdPubQuReCNoHazeAvgP\,dB for QuReC).
As shown in the top rows of \cref{fig:std-vis}, our outputs leave the smallest residual error on Rain100L and SOTS test images.
On the composite inputs of the one-to-any combinations in the bottom rows, existing blind methods return a single fixed output per image, whereas our network selectively removes only the degradation types specified by each request.
Results for the five-task setting and on real photographs are provided in \cref{sec:supp-fivetask}.

\section{Discussion}
\label{sec:discussion}

\subsection{Ablation and Attribution}
\label{sec:attrib}
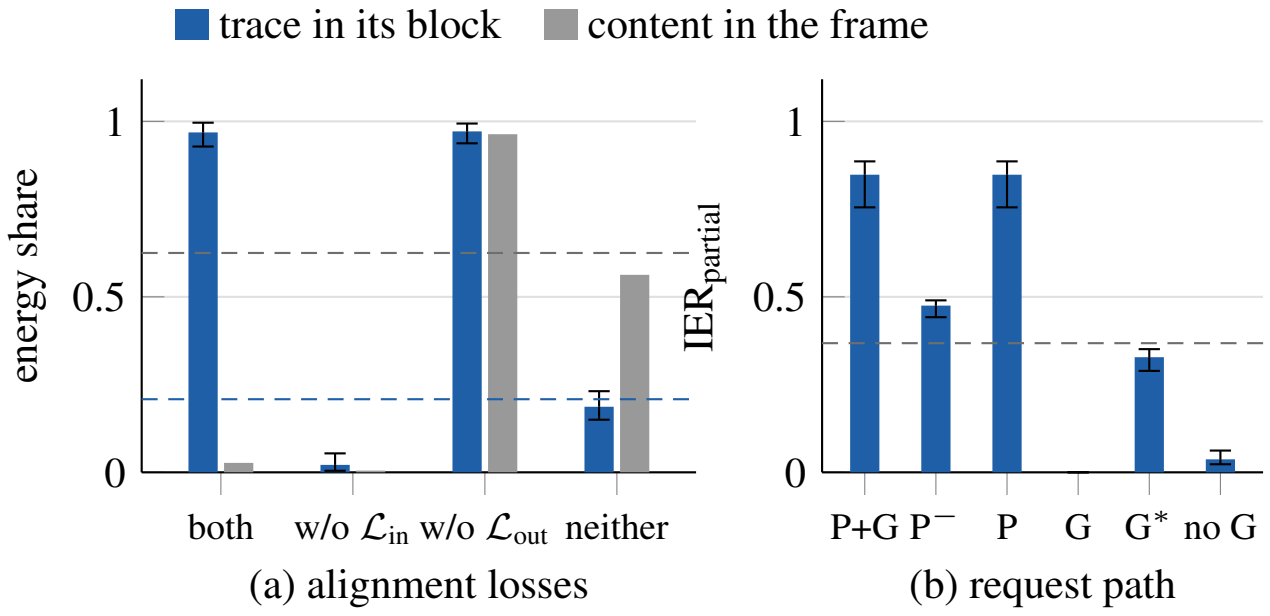
\begin{figure}[t]
  \centering
  \begin{tikzpicture}[inner sep=0pt, outer sep=0pt, font=\footnotesize]
    \begin{axis}[
      name=bars, at={(0,0)}, anchor=north west,
      scale only axis, width=0.44\linewidth, height=2.6cm,
      ybar=1.2pt, bar width=5.5pt, ymin=0, ymax=1.12, ytick={0,0.5,1}, yticklabels={0,0.5,1},
      xtick={0,1,2,3}, xmin=-0.6, xmax=3.6,
      xticklabels={both, w/o $\mathcal{L}_\text{in}$, w/o $\mathcal{L}_\text{out}$, neither}, xticklabel style={font=\scriptsize, anchor=north, text height=1.6ex, text depth=0.4ex, yshift=-1pt},
      tick label style={font=\footnotesize}, ylabel={energy share}, ylabel style={font=\footnotesize}, ylabel near ticks, ylabel shift=3pt, yticklabel style={inner sep=2pt, xshift=-1pt},
      axis lines*=left, ymajorgrids, grid style={black!12},
      legend style={at={(0.75,1.03)}, anchor=south, legend columns=2, draw=none, font=\footnotesize, /tikz/every even column/.append style={column sep=6pt}},
      legend cell align=left, clip=false, legend image code/.code={\draw[#1, draw=none] (0cm,-0.08cm) rectangle (0.22cm,0.12cm);},
    ]
      \addplot[fill=figblue, draw=none, error bars/.cd, y dir=both, y explicit]
        table[x=x, y=own, y error plus expr=\thisrow{own_hi}-\thisrow{own}, y error minus expr=\thisrow{own}-\thisrow{own_lo}] {figures/align/sep_enc1.dat};
      \addlegendentry{trace in its block}
      \addplot[fill=figgray!70, draw=none] table[x=x, y=content] {figures/align/sep_enc1.dat};
      \addlegendentry{content in the frame}
      \draw[figblue, densely dashed, thin] (axis cs:-0.6,0.2083) -- (axis cs:3.6,0.2083);
      \draw[figgray, densely dashed, thin] (axis cs:-0.6,0.625) -- (axis cs:3.6,0.625);
    \end{axis}
    \coordinate (capy) at ($(bars.outer south)+(0,-4pt)$);
    \node[anchor=north] at (bars.south |- capy) {(a) alignment losses};
    \begin{axis}[
      name=path, at={($(bars.north east)+(0.10\linewidth,0)$)}, anchor=north west,
      scale only axis, width=0.35\linewidth, height=2.6cm,
      ybar, bar width=5.5pt, ymin=0, ymax=1.12, ytick={0,0.5,1}, yticklabels={0,0.5,1}, ylabel={IER$_\text{partial}$}, ylabel style={font=\footnotesize}, ylabel near ticks, ylabel shift=3pt, yticklabel style={inner sep=2pt, xshift=-1pt},
      xtick={0,1,2,3,4,5}, xmin=-0.6, xmax=5.6, xticklabels={P+G, P$^{-}$, P, G, G$^{\ast}$, no G}, xticklabel style={font=\scriptsize, text height=1.6ex, text depth=0.4ex, anchor=north, yshift=-1pt},
      tick label style={font=\footnotesize}, axis lines*=left, ymajorgrids, grid style={black!12}, clip=false,
    ]
      \pgfmathsetmacro\upa{\nAttribOursHalf-\nAttribOursOne}\pgfmathsetmacro\dna{\nAttribOursOne-\nAttribOursTwo}
      \pgfmathsetmacro\upb{\nAttribProjHalf-\nAttribProjOne}\pgfmathsetmacro\dnb{\nAttribProjOne-\nAttribProjTwo}
      \pgfmathsetmacro\upc{\nAttribGateHalf-\nAttribGateOne}\pgfmathsetmacro\dnc{\nAttribGateOne-\nAttribGateTwo}
      \pgfmathsetmacro\upe{\nAttribNoTrunkHalf-\nAttribNoTrunkOne}\pgfmathsetmacro\dne{\nAttribNoTrunkOne-\nAttribNoTrunkTwo}
      \pgfmathsetmacro\upd{\nAttribPinnedHalf-\nAttribPinnedOne}\pgfmathsetmacro\dnd{\nAttribPinnedOne-\nAttribPinnedTwo}
      \pgfmathsetmacro\upf{\nAttribNoGateHalf-\nAttribNoGateOne}\pgfmathsetmacro\dnf{\nAttribNoGateOne-\nAttribNoGateTwo}
      \addplot[fill=figblue, draw=none, error bars/.cd, y dir=both, y explicit] coordinates {(0,\nAttribOursOne) += (0,\upa) -= (0,\dna) (1,\nAttribNoTrunkOne) += (0,\upe) -= (0,\dne) (2,\nAttribProjOne) += (0,\upb) -= (0,\dnb) (3,\nAttribGateOne) += (0,\upc) -= (0,\dnc) (4,\nAttribPinnedOne) += (0,\upd) -= (0,\dnd) (5,\nAttribNoGateOne) += (0,\upf) -= (0,\dnf)};
      \draw[figgray, densely dashed, thin] (axis cs:-0.6,\nProtCeilIgnore) -- (axis cs:5.6,\nProtCeilIgnore);
    \end{axis}
    \node[anchor=north] at (path.south |- capy) {(b) request path};
  \end{tikzpicture}
  \caption{Ablation. (a) Trace energy in its block and clean content in the frame at the first encoder stage, for runs differing only in the loss weights. Whiskers span noise, rain, and haze, and dashed lines mark chance. (b) $\text{IER}_\text{partial}$ of one trained network with the request on projection and gate (P+G), P+G with an unprojected trunk input (P$^{-}$), the projection (P), the gate (G), G with the projection pinned to the default request (G$^{\ast}$), or P without the gate (no G). Whiskers mark 0.5 and 2\,dB, the dashed line the request-ignoring ceiling.}
  \label{fig:align}
\end{figure}
\begin{table}[t]
  \centering
  \caption{Complexity for a $256 \times 256$ input (batch 1, fp32, one RTX 5090).}
  \label{tab:complexity}
  \footnotesize
  \setlength{\tabcolsep}{4pt}
  \begin{tabular}{@{}l ccc@{}}
    \toprule
    Method & Params (M) & GMACs & Runtime (ms) \\
    \midrule
    AirNet~\cite{airnet} & \nCxAirNetParams & \nCxAirNetGmacs & \nCxAirNetMs \\
    PromptIR~\cite{promptir} & \nCxPromptIRParams & \nCxPromptIRGmacs & \nCxPromptIRMs \\
    AdaIR~\cite{adair} & \nCxAdaIRParams & \nCxAdaIRGmacs & \nCxAdaIRMs \\
    MoCE-IR~\cite{moce-ir} & \nCxMoCEIRParams & \nCxMoCEIRGmacs & \nCxMoCEIRMs \\
    Ours & \nCxOursParams & \nCxOursGmacs & \nCxOursMs \\
    \bottomrule
  \end{tabular}
\end{table}
\runin{Alignment losses.}
The two alignment losses serve complementary roles (\cref{fig:align}a).
The in-block loss $\mathcal{L}_\text{in}$ places each degradation in its block, while the out-of-block loss $\mathcal{L}_\text{out}$ keeps clean content out of the frame.
Without $\mathcal{L}_\text{in}$, the in-block share falls from \nAlignOwnBoth{} to \nAlignOwnNoIn{}, below chance, and without $\mathcal{L}_\text{out}$, the content share in the frame rises from \nAlignContentBoth{} to \nAlignContentNoOut{}, above chance.

\runin{Request path.}
The frame projection carries the request (\cref{fig:align}b).
P alone matches the full model across all margins (\nAttribProjHalf{} / \nAttribProjOne{} / \nAttribProjTwo), whereas G alone executes no partial request (\nAttribGateOne).
P$^{-}$ drops to \nAttribNoTrunkOne{}, so the trunk path must also be closed.
G$^{\ast}$ drops to \nAttribPinnedOne{}, below the \nProtCeilIgnore{} ceiling of a request-ignoring output.
Without the gate (no G), execution drops to \nAttribNoGateOne{} and $\sigma = 15$ PSNR to \nNoGateDnFifteenP\,dB, as the gate carries strength and the projection carries the request (further analysis in \cref{sec:supp-analysis}).

\runin{Cost.}
A request adds no parameters, as it only selects blocks of the fixed frame.
Our network has \nCxOursParams\,M parameters and \nCxOursGmacs{} GMACs, fewer than PromptIR and AdaIR, and runs in \nCxOursMs\,ms per image (\cref{tab:complexity}).

\begin{figure}[t]
  \centering
  \begin{tikzpicture}[inner sep=0pt, outer sep=0pt, font=\footnotesize]
    \pgfmathsetlengthmacro{\pw}{0.32\linewidth}
    \pgfmathsetlengthmacro{\gap}{0.02\linewidth}
    \pgfmathsetlengthmacro{\bx}{0.08\linewidth}
    \node[draw=figblue!35, fill=figblue!6, rounded corners=3pt, inner xsep=5pt, inner ysep=3.5pt, anchor=west] (q) at (\bx,0) {\itshape ``Can you clean up the grain in this shot?''\strut};
    \coordinate (u) at ({0.5*\bx-1pt},0);
    \fill[black!55] ($(u)+(0,3.2pt)$) circle (2.6pt);
    \fill[black!55] ($(u)+(-4.6pt,-5.6pt)$) arc[start angle=180, end angle=0, radius=4.6pt] -- cycle;
    \draw[figgray!70, fill=figgray!6, rounded corners=3pt] (\bx,-15pt) rectangle (\linewidth,-41pt);
    \draw[-{Stealth[length=3.5pt]}, black!60] (q.south) -- (q.south |- 0,-15pt);
    \node[anchor=north west] at ($(\bx,-15pt)+(5pt,-3.5pt)$) {\textbf{frozen vision-language model} (text only)\strut};
    \node[anchor=south west] at ($(\bx,-41pt)+(5pt,3pt)$) {noise: \textbf{remove} $\cdot$ rain: \textbf{keep} $\cdot$ haze: \textbf{keep}\strut};
    \node[anchor=south east, text=figblue] at ($(\linewidth,-41pt)+(-5pt,3pt)$) {$S = \{\text{noise}\} \mapsto 100$\strut};
    \coordinate (r) at ({0.5*\bx-1pt},-28pt);
    \draw[figblue, line width=0.6pt] ($(r)+(0,4pt)$) -- ($(r)+(0,6.5pt)$);
    \fill[figblue] ($(r)+(0,7pt)$) circle (1pt);
    \fill[figblue, rounded corners=1.5pt] ($(r)+(-5.5pt,-4.5pt)$) rectangle ($(r)+(5.5pt,4pt)$);
    \fill[white] ($(r)+(-2.3pt,-0.3pt)$) circle (1.1pt) ($(r)+(2.3pt,-0.3pt)$) circle (1.1pt);
    \foreach \k/\i/\txt/\req in {keep_rain/0/{``Can you clean up the grain in this shot?''}/{$S = \{\text{noise}\}$},
                                 derain/1/{``Can you clear the drops off but leave the grain alone?''}/{$S = \{\text{rain}\}$},
                                 abstain/2/{``Add more rain to this photo.''}/{rain: abstain, $S = \{\}$}} {
      \node[anchor=north west] (p\i) at ({\i*(\pw+\gap)},-82pt) {\includegraphics[width=\pw]{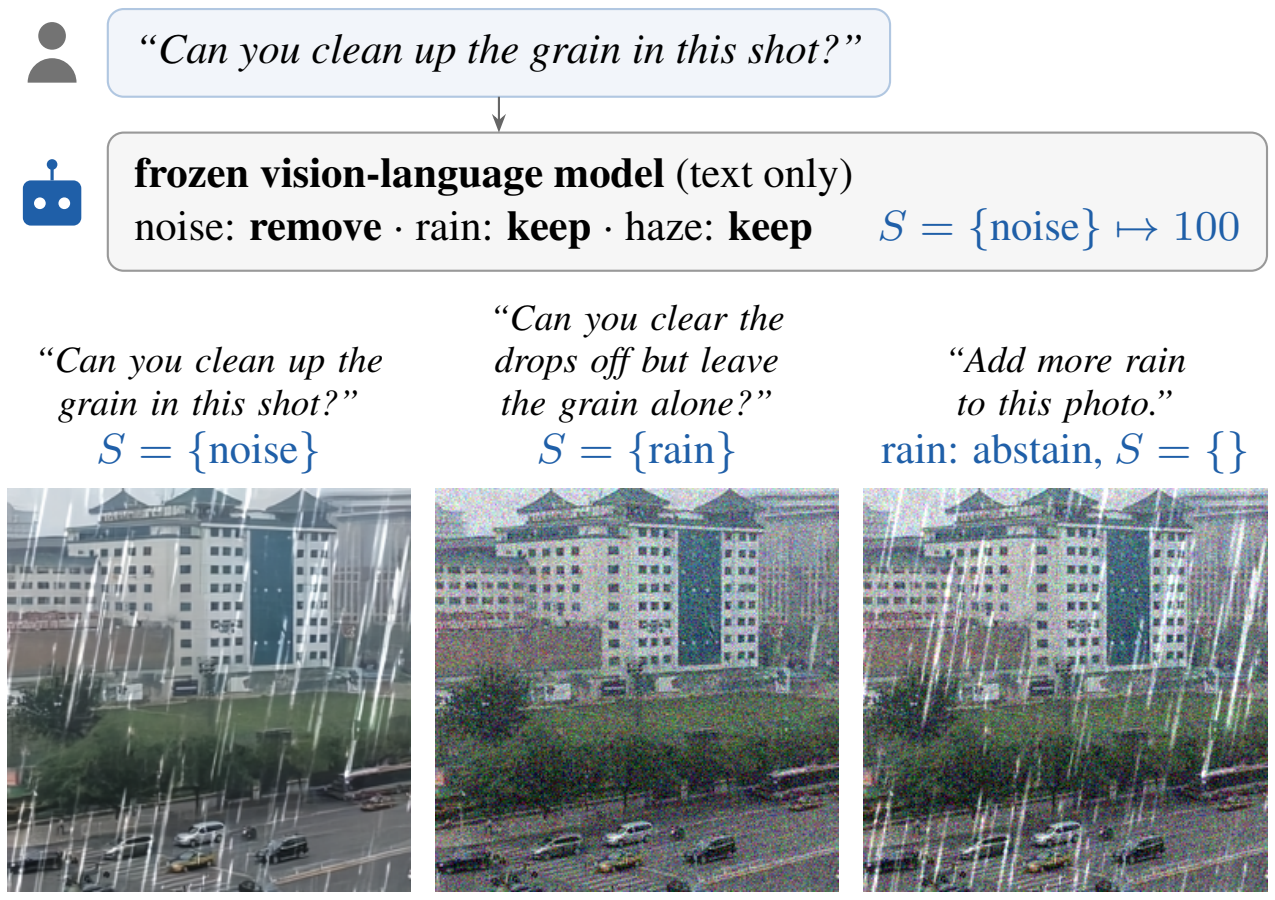}};
      \node[anchor=south, text=figblue] (s\i) at ($(p\i.north)+(0,2pt)$) {\req\strut};
      \node[anchor=south, text width=\pw, align=center, font=\scriptsize\itshape] at (s\i.north) {\txt\strut};
    }
  \end{tikzpicture}
  \caption{Text requests on an input with noise and rain, shown on the same crop across panels. Given only the text, a frozen vision-language model answers remove, keep, or abstain per degradation, $S$ collects the removals, and the same network executes $S$ in one pass. Sentences are held out. Adding rain is outside the task, so the parser abstains and $S = \{\}$ returns the input.}
  \label{fig:app}
\end{figure}
\subsection{Application: Text Requests}
\label{sec:app}
Because a request is a set of $K$ bits, any front end that outputs $K$ bits can issue it.
As an example, a frozen 4-bit vision-language model (Qwen3-VL-32B~\cite{qwen3vl}), given only the text, reads a sentence and answers remove, keep, or abstain for each degradation, where $S$ collects the removals.
Our network remains unchanged and receives only $S$, and no language model is used on the restoration path or in the benchmark evaluations.
We test it on \nAppN{} held-out English sentences written without knowledge of the parser, whose labels are confirmed by independent blind relabeling.
The parser recovers the exact set for all \nAppNSup{} sentences that ask to remove or keep (exact-set accuracy \nAppSupAcc), whereas trivial rules reach only \nAppAllRemove{} (remove all) and \nAppAllKeep{} (keep all).
It turns none of the \nAppKeepCoords{} degradations that a sentence asks to keep into a removal, and abstains on every sentence requesting an unsupported edit such as adding rain.
\Cref{fig:app} shows sentences, their parsed sets, and the outputs.

\subsection{Limitations}
\label{sec:limit}
Although a single network accepts all $2^K$ requests, execution accuracy declines as more degradations co-occur, from \nCapOursLayerOne{} and \nCapOursLayerTwo{} with one or two to \nCapOursLayerThree{} with all three (\cref{tab:grid}).
Improving execution when all three degradations co-occur is a promising direction for future work.

\section{Conclusion}
\label{sec:concl}
We formalize blind one-to-any IR, in which a single blind network removes the degradations specified by a request and preserves the rest without being told which ones are present.
By projecting the specified blocks of a fixed degradation-aligned feature frame out of its skip-connection features, our network executes each request in one forward pass.
Its three-task model executes partial requests at a rate far above the ceiling of any method that ignores the request.
On CCDD-11, where OneRestore and CURE receive the types as text, our model leads in average PSNR for both full and selective removal.
With the default request, the three-task model also achieves superior performance on the standard all-in-one benchmark.
Because a request is a set of $K$ bits, any front end that outputs such a set can drive the network, including a vision-language model reading only text.

{
    \small
    \bibliographystyle{styles/ieeenat_fullname_unsrt}
    \bibliography{references}
}

\clearpage
\setcounter{section}{0}
\setcounter{subsection}{0}
\setcounter{table}{0}
\setcounter{figure}{0}
\setcounter{equation}{0}
\renewcommand{\thesection}{S\arabic{section}}
\renewcommand{\thesubsection}{\thesection.\arabic{subsection}}
\renewcommand{\thetable}{S\arabic{table}}
\renewcommand{\thefigure}{S\arabic{figure}}
\renewcommand{\theequation}{S\arabic{equation}}
\renewcommand{\theHsection}{S\arabic{section}}
\renewcommand{\theHsubsection}{\theHsection.\arabic{subsection}}
\renewcommand{\theHtable}{S\arabic{table}}
\renewcommand{\theHfigure}{S\arabic{figure}}
\renewcommand{\theHequation}{S\arabic{equation}}
\renewcommand{\topfraction}{0.95}
\renewcommand{\bottomfraction}{0.95}
\renewcommand{\textfraction}{0.05}
\renewcommand{\floatpagefraction}{0.85}
\maketitlesupplementary

\section{Implementation and Protocol Details}
\label{sec:supp-impl}

\subsection{Architecture and Training Details}
\runin{Backbone and feature frame.}
Our network builds on a four-level encoder--decoder Restormer~\cite{restormer} backbone with $[4, 6, 6, 8]$ transformer blocks, $[1, 2, 4, 8]$ attention heads, and $[48, 96, 192, 384]$ channels from stage $1$ to stage $4$, followed by $4$ refinement blocks.
The frozen orthonormal frame $D^{(\ell)} = [D^{(\ell)}_1, \dots, D^{(\ell)}_K] \in \mathbb{R}^{C_\ell \times K p_\ell}$ is placed at the first two encoder stages ($\ell \in \{1, 2\}$, with $C_1 = 48$ and $C_2 = 96$).
Each degradation block has width $p_1 = 10$ and $p_2 = 16$ in the three-task setting ($K = 3$), and $p_1 = 8$ and $p_2 = 16$ in the four- and five-task settings ($K \in \{4, 5\}$).
At the fourth-stage latent ($C_4 = 384$), the multiplicative gate concatenates the request-masked per-block energy ratios $r^{(1)}, r^{(2)} \in \mathbb{R}^K$ from the first two stages and maps them through a two-layer MLP (hidden width $64$, SiLU activation) to channel-wise scales $1 + \alpha \tanh(\mathrm{MLP}(r))$, with $\alpha \in \mathbb{R}^{C_4}$ initialized to zero.

\runin{Optimization.}
All models are trained for $200$ epochs using the objective of \cref{sec:objective} and AdamW ($\beta_1 = 0.9$, $\beta_2 = 0.999$, weight decay $10^{-2}$) at an initial learning rate of $2 \times 10^{-4}$, with a $15$-epoch linear warm-up followed by cosine annealing, $128 \times 128$ random crops, and an effective batch size of $32$ across two GPUs.
In the three- and five-task settings, Rain100L~\cite{jorder} provides $200$ training and $100$ test pairs; in the one-to-any setting on CCDD-11~\cite{onerestore,cure}, we use the official training and test splits and supervise request passes with its partial restoration targets.

\subsection{Evaluation Protocol and Request Sampling}
\label{sec:supp-protocol}
For $K$ degradation types, each of the $2^K - 1$ non-empty present subsets $P \subseteq \{1, \dots, K\}$ admits $2^{|P|}$ effective removal subsets $T = S \cap P \subseteq P$, yielding $\sum_{|P|=1}^{K} \binom{K}{|P|} 2^{|P|} = 3^K - 1$ combinations $(P, T)$, of which $3^K - 2^K$ involve non-empty removal ($T \neq \emptyset$).
In the three-task setting ($K = 3$: noise, rain, and haze), this produces $26$ combinations and $19$ partial-removal combinations synthesized from $30$ held-out scenes with disjoint rain and haze layers.
Because an output that ignores the request is identical across all requests on a given input $x_P$, it can lie closest in PSNR to at most one non-empty target per input, analytically capping $\text{IER}_\text{partial}$ at $(2^K - 1)/(3^K - 2^K) = 7/19 \approx \nProtCeilIgnore$ for $K = 3$ and at \nFiveOtaCeilIgnore{} for the evaluated $K = 5$ combinations.
During training, $10\%$ of batches execute a request pass (\cref{sec:train}): in half of these passes, $P$ and $S$ are sampled uniformly over all subsets to synthesize $x_P$ and $t_{P,\,S \cap P}$ under shared degradation parameters, and in the remaining half, the batch samples single-type removal, the empty request, or full removal.

\section{Extended Three-Task Results ($K = 3$)}
\label{sec:supp-grid}

\subsection{Full One-to-Any Combination Tables}
\begin{table}[t]
  \centering
  \caption{Request execution on the three-task ($K = 3$) one-to-any combinations of \cref{sec:protocol}. $\text{IER}_\text{partial}$ at margins of 0.5, 1, and 2\,dB, IER at 1\,dB by the number of present degradations $|P|$ and on requests that retain noise ($\text{keep } n$), and absent invariance (abs.). No exposure denotes the control trained without composite partial-target passes. \textsuperscript{c}\,Analytical ceiling for any request-ignoring output. Best in bold.}
  \label{tab:capability}
  \footnotesize
  \setlength{\tabcolsep}{1.2pt}
  \begin{tabular}{@{}l ccc ccc cc@{}}
    \toprule
    & \multicolumn{3}{c}{IER$_\text{partial}$} & \multicolumn{3}{c}{IER by $|P|$} & & \\
    \cmidrule(lr){2-4}\cmidrule(lr){5-7}
    Model & 0.5 & 1 & 2 & 1 & 2 & 3 & keep $n$ & abs. \\
    \midrule
    Ignoring\textsuperscript{c} & \nProtCeilIgnore & \nProtCeilIgnore & \nProtCeilIgnore & -- & -- & -- & -- & -- \\
    \midrule
    No exposure & \nAttribNoExpHalf & \nAttribNoExpOne & \nAttribNoExpTwo & \nCapNoExpLayerOne & \nCapNoExpLayerTwo & \nCapNoExpLayerThree & \nCapNoExpNonoise & \nCapNoExpAbsent \\
    Ours & \best{\nAttribOursHalf} & \best{\nAttribOursOne} & \best{\nAttribOursTwo} & \best{\nCapOursLayerOne} & \best{\nCapOursLayerTwo} & \best{\nCapOursLayerThree} & \best{\nCapOursNonoise} & \best{\nCapOursAbsent} \\
    \bottomrule
  \end{tabular}
\end{table}

\begin{table}[t]
  \centering
  \caption{Selective restoration PSNR (dB) to the partial targets on the three-task ($K = 3$) one-to-any combinations when removing one of two co-occurring degradations (top) or one or two of three (bottom), averaged over all requests $S$ with $S \cap P = T$, including requests that also specify the absent type. No exp.\ denotes the control without request exposure. Best in bold.}
  \label{tab:selective}
  \footnotesize
  \setlength{\tabcolsep}{2.2pt}
  \begin{tabular}{@{}ll cc l cc@{}}
    \toprule
    Degradation & Task & No exp. & Ours & Task & No exp. & Ours \\
    \midrule
    Noise + rain & Denoise & \best{\nSelNoExpNRDn} & \nSelOursNRDn & Derain & \nSelNoExpNRDr & \best{\nSelOursNRDr} \\
    Noise + haze & Denoise & \nSelNoExpNHDn & \best{\nSelOursNHDn} & Dehaze & \nSelNoExpNHDh & \best{\nSelOursNHDh} \\
    Rain + haze & Derain & \nSelNoExpRHDr & \best{\nSelOursRHDr} & Dehaze & \nSelNoExpRHDh & \best{\nSelOursRHDh} \\
    Average & -- & \nSelNoExpAvgFirst & \best{\nSelOursAvgFirst} & -- & \nSelNoExpAvgSecond & \best{\nSelOursAvgSecond} \\
    \midrule
    All three & Remove one & \nSelNoExpTriSingle & \best{\nSelOursTriSingle} & Remove two & \nSelNoExpTriDouble & \best{\nSelOursTriDouble} \\
    \bottomrule
  \end{tabular}
\end{table}

\Cref{tab:capability} reports the complete execution metrics on the $K = 3$ one-to-any combinations, including the execution rate on requests that retain noise while removing rain or haze ($\text{keep } n$), where our network reaches \nCapOursNonoise{} against \nCapNoExpNonoise{} for the control without request exposure.
On the empty request ($S = \emptyset$), outputs remain at \nCapEmptyLo--\nCapEmptyHi\,dB PSNR to the input across all combinations.
\Cref{tab:selective} provides the full per-pair and triple selective restoration PSNR breakdown corresponding to \cref{sec:o2a}.
When removing one of two co-occurring degradations, request exposure raises average PSNR from \nSelNoExpAvgFirst{} to \nSelOursAvgFirst\,dB on the first degradation and from \nSelNoExpAvgSecond{} to \nSelOursAvgSecond\,dB on the second; when all three co-occur, it improves single- and double-degradation removal from \nSelNoExpTriSingle{} and \nSelNoExpTriDouble\,dB to \nSelOursTriSingle{} and \nSelOursTriDouble\,dB, respectively.

\subsection{Continuous Strength Interpolation}
\label{sec:supp-intensity}
Because every request $S \subseteq \{1, \dots, K\}$ produces its own output in one forward pass, intermediate removal strengths for an individual degradation $k \in P$ can be formed without added parameters by linearly interpolating in pixel space between the output that retains $k$ and the output that removes $k$, $(1 - \lambda)\,f(x_P, S \setminus \{k\}) + \lambda\,f(x_P, S \cup \{k\})$ for $\lambda \in [0, 1]$.
On combinations with at least two degradations present ($|P| \ge 2$), a global blend between the degraded input and the full-removal output cannot vary the strength of one degradation while preserving or removing the others independently.
Across intermediate target strengths, interpolating between request outputs exceeds the best global blend by $+$\nCapInterpLo{} to $+$\nCapInterpHi\,dB in average PSNR per degradation.

\section{Five-Task and Real-World Evaluation}
\label{sec:supp-fivetask}

\subsection{Five-Task One-to-Any Results ($K = 5$)}
\label{sec:supp-five-o2a}
\begin{figure*}[t]
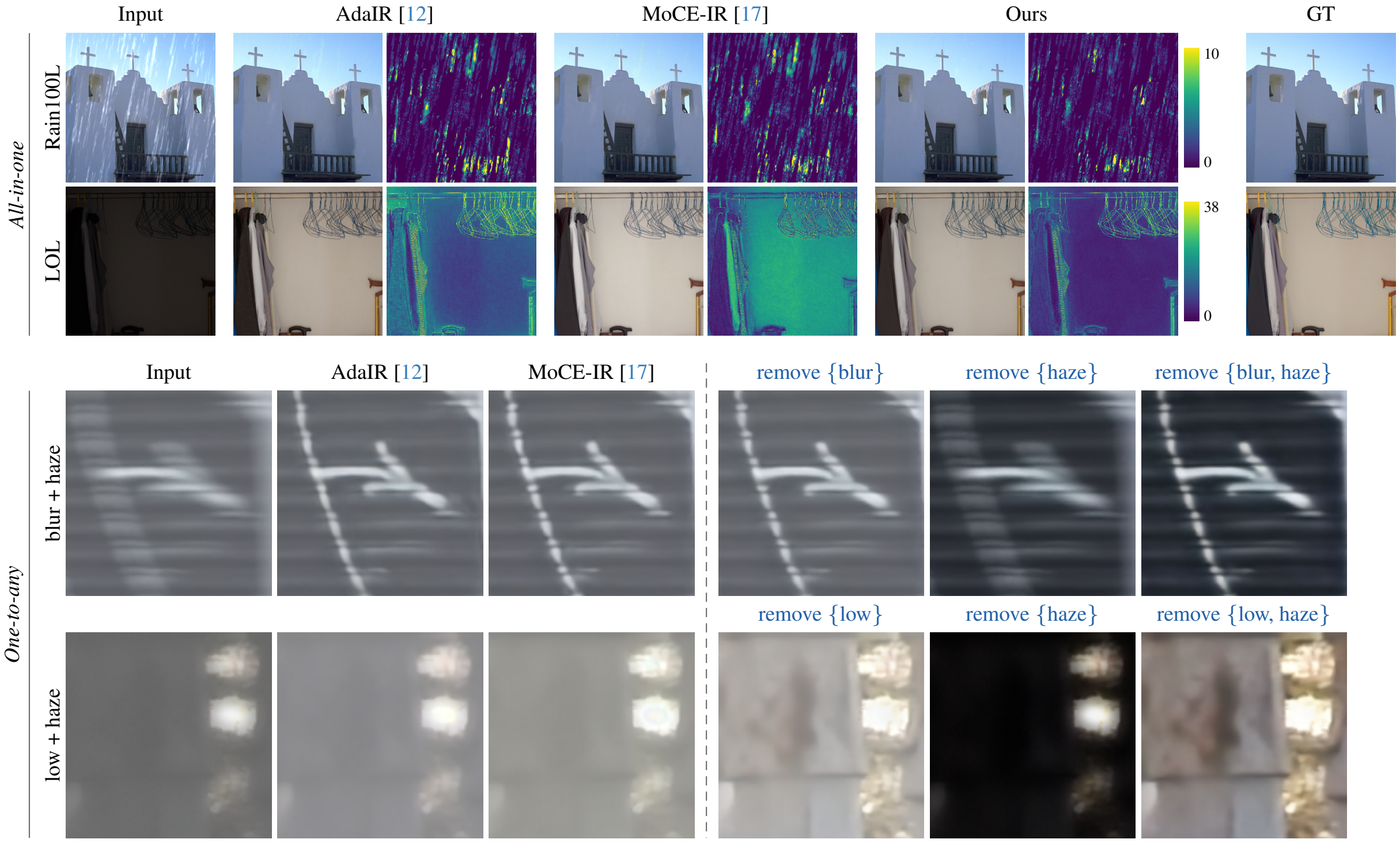

  \centering
  \begin{tikzpicture}[inner sep=0pt, outer sep=0pt, font=\scriptsize]
    \pgfmathsetlengthmacro{\qw}{0.098\linewidth}
    \pgfmathsetlengthmacro{\pg}{0.003\linewidth}
    \pgfmathsetlengthmacro{\mg}{0.012\linewidth}
    \pgfmathsetlengthmacro{\cb}{0.045\linewidth}
    \pgfmathsetlengthmacro{\xgt}{\qw+\mg+3*(2*\qw+\pg+\mg)-\mg+\cb}
    \foreach \r/\lab/\mx in {0/{Rain100L}/\nFiveAioResMaxRain, 1/{LOL}/\nFiveAioResMaxLow} {
      \pgfmathsetlengthmacro{\yy}{-\r*(\qw+\pg)}
      \node[anchor=north west] at (0, \yy) {\includegraphics[width=\qw]{figures/fivevis/AIO\r_input.png}};
      \foreach \k/\c in {adair/0, moceir/1, ours/2} {
        \pgfmathsetlengthmacro{\xx}{\qw+\mg+\c*(2*\qw+\pg+\mg)}
        \node[anchor=north west] at (\xx, \yy) {\includegraphics[width=\qw]{figures/fivevis/AIO\r_\k.png}};
        \node[anchor=north west] at ({\xx+\qw+\pg}, \yy) {\includegraphics[width=\qw]{figures/fivevis/AIO\r_\k_err.png}};
      }
      \pgfmathsetlengthmacro{\bx}{\qw+\mg+3*(2*\qw+\pg+\mg)-\mg+2pt}
      \pgfmathsetlengthmacro{\bh}{0.80*\qw}
      \node[anchor=north west] at (\bx, {\yy-0.10*\qw}) {\includegraphics[width=0.010\linewidth, height=\bh]{figures/viridis_bar.png}};
      \node[anchor=north west, font=\tiny] at ({\bx+0.010\linewidth+1.5pt}, {\yy-0.10*\qw}) {\mx};
      \node[anchor=south west, font=\tiny] at ({\bx+0.010\linewidth+1.5pt}, {\yy-(0.10+0.80)*\qw}) {0};
      \node[anchor=north west] at (\xgt, \yy) {\includegraphics[width=\qw]{figures/fivevis/AIO\r_gt.png}};
      \node[rotate=90, anchor=south] at ({-2pt}, {\yy-0.5*\qw}) {\lab};
    }
    \node[anchor=base, text height=1.6ex, text depth=0.4ex] at ({0.5*\qw}, 4pt) {Input};
    \foreach \c/\h in {0/{AdaIR~\cite{adair}}, 1/{MoCE-IR~\cite{moce-ir}}, 2/{Ours}} {
      \node[anchor=base, text height=1.6ex, text depth=0.4ex] at ({\qw+\mg+\c*(2*\qw+\pg+\mg)+\qw+0.5*\pg}, 4pt) {\h};
    }
    \node[anchor=base, text height=1.6ex, text depth=0.4ex] at ({\xgt+0.5*\qw}, 4pt) {GT};
    \draw[figgray, thin] (-12pt, 0) -- (-12pt, {-2*\qw-\pg});
    \node[rotate=90, anchor=south, font=\scriptsize\itshape] at (-14pt, {-\qw-0.5*\pg}) {All-in-one};
    \pgfmathsetlengthmacro{\yb}{2*\qw+\pg+18pt}
    \begin{scope}[shift={(0,-\yb)}]
      \pgfmathsetlengthmacro{\pw}{0.135\linewidth}
      \pgfmathsetlengthmacro{\gp}{0.004\linewidth}
      \pgfmathsetlengthmacro{\rh}{\pw+12pt}
      \foreach \p/\r in {BH/0, LH/1} {
        \node[anchor=north west] (\p input) at ({0*(\pw+\gp)},{-\r*\rh}) {\includegraphics[width=\pw]{figures/fivevis/\p_input.png}};
        \node[anchor=north west] (\p adair) at ({1*(\pw+\gp)},{-\r*\rh}) {\includegraphics[width=\pw]{figures/fivevis/\p_adair.png}};
        \node[anchor=north west] (\p moceir) at ({2*(\pw+\gp)},{-\r*\rh}) {\includegraphics[width=\pw]{figures/fivevis/\p_moceir.png}};
        \node[anchor=north west] (\p ra) at ({3*(\pw+\gp)+0.012\linewidth},{-\r*\rh}) {\includegraphics[width=\pw]{figures/fivevis/\p_ra.png}};
        \node[anchor=north west] (\p rb) at ({4*(\pw+\gp)+0.012\linewidth},{-\r*\rh}) {\includegraphics[width=\pw]{figures/fivevis/\p_rb.png}};
        \node[anchor=north west] (\p rab) at ({5*(\pw+\gp)+0.012\linewidth},{-\r*\rh}) {\includegraphics[width=\pw]{figures/fivevis/\p_rab.png}};
      }
      \node[anchor=south, rotate=90] at ($(BHinput.west)+(-2pt,0)$) {blur + haze};
      \node[anchor=south, rotate=90] at ($(LHinput.west)+(-2pt,0)$) {low + haze};
      \node[anchor=south, text=figblue] at ($(BHra.north)+(0,1.5pt)$) {remove \{blur\}\strut};
      \node[anchor=south, text=figblue] at ($(BHrb.north)+(0,1.5pt)$) {remove \{haze\}\strut};
      \node[anchor=south, text=figblue] at ($(BHrab.north)+(0,1.5pt)$) {remove \{blur, haze\}\strut};
      \node[anchor=south, text=figblue] at ($(LHra.north)+(0,1.5pt)$) {remove \{low\}\strut};
      \node[anchor=south, text=figblue] at ($(LHrb.north)+(0,1.5pt)$) {remove \{haze\}\strut};
      \node[anchor=south, text=figblue] at ($(LHrab.north)+(0,1.5pt)$) {remove \{low, haze\}\strut};
      \node[anchor=south] at ($(BHinput.north)+(0,1.5pt)$) {Input\strut};
      \node[anchor=south] at ($(BHadair.north)+(0,1.5pt)$) {AdaIR~\cite{adair}\strut};
      \node[anchor=south] at ($(BHmoceir.north)+(0,1.5pt)$) {MoCE-IR~\cite{moce-ir}\strut};
      \draw[figgray, densely dashed, thin] ($(BHmoceir.north east)!0.5!(BHra.north west)+(0,9pt)$) -- ($(LHmoceir.south east)!0.5!(LHra.south west)$);
      \draw[figgray, thin] (-12pt, 0) -- (-12pt, {-\pw-\rh});
      \node[rotate=90, anchor=south, font=\scriptsize\itshape] at (-14pt, {-0.5*(\pw+\rh)}) {One-to-any};
    \end{scope}
  \end{tikzpicture}
  \caption{Qualitative comparison of five-task blind methods and ours ($K = 5$). Top: single-degradation test images on Rain100L and LOL under the default request, each output followed by its error map (absolute difference to the GT in 8-bit intensity, one shared scale per image). Bottom: composite inputs with blur + haze and low light + haze from the five-task one-to-any combinations, with one output per input for existing blind methods and one per request for ours.}
  \label{fig:five-vis}
\end{figure*}

We evaluate our five-task model ($K = 5$: Gaussian noise, rain, haze, motion blur, and low light) on the five-task one-to-any combinations synthesized from $30$ held-out scenes, where combinations involving motion blur use paired real blurry and sharp frames from GoPro~\cite{gopro}.
As reported in \cref{tab:five-o2a}, a single network achieves an $\text{IER}_\text{partial}$ of \nFiveOtaOursHalf{}, \nFiveOtaOursOne{}, and \nFiveOtaOursTwo{} at margins of $0.5$, $1$, and $2$\,dB, more than double the \nFiveOtaCeilIgnore{} ceiling of a request-ignoring output, alongside \nFiveOtaOursAbsent{} absent invariance.
Execution accuracy grades smoothly with the number of co-occurring degradations $|P|$, reaching \nFiveOtaOursLayerOne{} and \nFiveOtaOursLayerTwo{} for $|P| = 1$ and $2$, and \nFiveOtaOursLayerThree{}, \nFiveOtaOursLayerFour{}, and \nFiveOtaOursLayerFive{} for $|P| = 3, 4$, and $5$.
The bottom rows of \cref{fig:five-vis} compare our selective outputs against five-task AdaIR~\cite{adair} and MoCE-IR~\cite{moce-ir} on composite inputs with blur + haze and low light + haze: existing blind models return a single fixed output per image, whereas our network removes only the requested subset in one forward pass per request.

\begin{table}[t]
  \centering
  \caption{Request execution on the five-task ($K = 5$) one-to-any combinations. $\text{IER}_\text{partial}$ at margins of 0.5, 1, and 2\,dB, IER at 1\,dB by the number of present degradations $|P| \in \{1, \dots, 5\}$, and absent invariance (abs.). \textsuperscript{c}\,Analytical ceiling for any request-ignoring output.}
  \label{tab:five-o2a}
  \footnotesize
  \setlength{\tabcolsep}{1.5pt}
  \begin{tabular}{@{}l ccc ccccc c@{}}
    \toprule
    & \multicolumn{3}{c}{IER$_\text{partial}$} & \multicolumn{5}{c}{IER by $|P|$} & \\
    \cmidrule(lr){2-4}\cmidrule(lr){5-9}
    Model & 0.5 & 1 & 2 & 1 & 2 & 3 & 4 & 5 & abs. \\
    \midrule
    Ignoring\textsuperscript{c} & \nFiveOtaCeilIgnore & \nFiveOtaCeilIgnore & \nFiveOtaCeilIgnore & -- & -- & -- & -- & -- & -- \\
    \midrule
    Ours & \nFiveOtaOursHalf & \nFiveOtaOursOne & \nFiveOtaOursTwo & \nFiveOtaOursLayerOne & \nFiveOtaOursLayerTwo & \nFiveOtaOursLayerThree & \nFiveOtaOursLayerFour & \nFiveOtaOursLayerFive & \nFiveOtaOursAbsent \\
    \bottomrule
  \end{tabular}
\end{table}

\subsection{Five-Task All-in-One Results ($K = 5$)}
\label{sec:supp-five-aio}
\begin{table*}[t]
  \centering
  \caption{All-in-one restoration across five tasks (PSNR/SSIM; denoising on BSD68 at $\sigma = 25$). ``Ours'' uses the default request. $^{\ast}$\,Receives the degradation type as text. \ddag\,Trains dehazing on the full OTS set instead of the 72{,}135-image subset. Other values as reported. Best PSNR in bold, second underlined.}
  \label{tab:fivetask}
  \footnotesize
  \setlength{\tabcolsep}{4.5pt}
  \begin{tabular}{@{}l cccccc@{}}
    \toprule
    & Denoise & Derain & Dehaze & Deblur & Low-light & \\
    Method & BSD68 & Rain100L & SOTS & GoPro & LOL & Average \\
    \midrule
    \multicolumn{7}{@{}l}{\textit{General restoration}} \\
    NAFNet~\cite{nafnet}    & \nFivePubNAFNetDnP/\nFivePubNAFNetDnS{} & \nFivePubNAFNetRainP/\nFivePubNAFNetRainS{} & \nFivePubNAFNetHazeP/\nFivePubNAFNetHazeS{} & \nFivePubNAFNetBlurP/\nFivePubNAFNetBlurS{} & \nFivePubNAFNetLowP/\nFivePubNAFNetLowS{} & \nFivePubNAFNetAvgP/\nFivePubNAFNetAvgS \\
    HINet~\cite{hinet}     & \nFivePubHINetDnP/\nFivePubHINetDnS{} & \nFivePubHINetRainP/\nFivePubHINetRainS{} & \nFivePubHINetHazeP/\nFivePubHINetHazeS{} & \nFivePubHINetBlurP/\nFivePubHINetBlurS{} & \nFivePubHINetLowP/\nFivePubHINetLowS{} & \nFivePubHINetAvgP/\nFivePubHINetAvgS \\
    MPRNet~\cite{mprnet}    & \nFivePubMPRNetDnP/\nFivePubMPRNetDnS{} & \nFivePubMPRNetRainP/\nFivePubMPRNetRainS{} & \nFivePubMPRNetHazeP/\nFivePubMPRNetHazeS{} & \nFivePubMPRNetBlurP/\nFivePubMPRNetBlurS{} & \nFivePubMPRNetLowP/\nFivePubMPRNetLowS{} & \nFivePubMPRNetAvgP/\nFivePubMPRNetAvgS \\
    DGUNet    & \nFivePubDGUNetDnP/\nFivePubDGUNetDnS{} & \nFivePubDGUNetRainP/\nFivePubDGUNetRainS{} & \nFivePubDGUNetHazeP/\nFivePubDGUNetHazeS{} & \nFivePubDGUNetBlurP/\nFivePubDGUNetBlurS{} & \nFivePubDGUNetLowP/\nFivePubDGUNetLowS{} & \nFivePubDGUNetAvgP/\nFivePubDGUNetAvgS \\
    MIRNetV2~\cite{mirnetv2}  & \nFivePubMIRNetVTwoDnP/\nFivePubMIRNetVTwoDnS{} & \nFivePubMIRNetVTwoRainP/\nFivePubMIRNetVTwoRainS{} & \nFivePubMIRNetVTwoHazeP/\nFivePubMIRNetVTwoHazeS{} & \nFivePubMIRNetVTwoBlurP/\nFivePubMIRNetVTwoBlurS{} & \nFivePubMIRNetVTwoLowP/\nFivePubMIRNetVTwoLowS{} & \nFivePubMIRNetVTwoAvgP/\nFivePubMIRNetVTwoAvgS \\
    SwinIR~\cite{swinir}    & \nFivePubSwinIRDnP/\nFivePubSwinIRDnS{} & \nFivePubSwinIRRainP/\nFivePubSwinIRRainS{} & \nFivePubSwinIRHazeP/\nFivePubSwinIRHazeS{} & \nFivePubSwinIRBlurP/\nFivePubSwinIRBlurS{} & \nFivePubSwinIRLowP/\nFivePubSwinIRLowS{} & \nFivePubSwinIRAvgP/\nFivePubSwinIRAvgS \\
    Restormer~\cite{restormer} & \nFivePubRestormerDnP/\nFivePubRestormerDnS{} & \nFivePubRestormerRainP/\nFivePubRestormerRainS{} & \nFivePubRestormerHazeP/\nFivePubRestormerHazeS{} & \nFivePubRestormerBlurP/\nFivePubRestormerBlurS{} & \nFivePubRestormerLowP/\nFivePubRestormerLowS{} & \nFivePubRestormerAvgP/\nFivePubRestormerAvgS \\
    \midrule
    \multicolumn{7}{@{}l}{\textit{All-in-one}} \\
    DL~\cite{dl}           & \nFivePubDLDnP/\nFivePubDLDnS{} & \nFivePubDLRainP/\nFivePubDLRainS{} & \nFivePubDLHazeP/\nFivePubDLHazeS{} & \nFivePubDLBlurP/\nFivePubDLBlurS{} & \nFivePubDLLowP/\nFivePubDLLowS{} & \nFivePubDLAvgP/\nFivePubDLAvgS \\
    Transweather~\cite{transweather} & \nFivePubTransweatherDnP/\nFivePubTransweatherDnS{} & \nFivePubTransweatherRainP/\nFivePubTransweatherRainS{} & \nFivePubTransweatherHazeP/\nFivePubTransweatherHazeS{} & \nFivePubTransweatherBlurP/\nFivePubTransweatherBlurS{} & \nFivePubTransweatherLowP/\nFivePubTransweatherLowS{} & \nFivePubTransweatherAvgP/\nFivePubTransweatherAvgS \\
    TAPE         & \nFivePubTAPEDnP/\nFivePubTAPEDnS{} & \nFivePubTAPERainP/\nFivePubTAPERainS{} & \nFivePubTAPEHazeP/\nFivePubTAPEHazeS{} & \nFivePubTAPEBlurP/\nFivePubTAPEBlurS{} & \nFivePubTAPELowP/\nFivePubTAPELowS{} & \nFivePubTAPEAvgP/\nFivePubTAPEAvgS \\
    AirNet~\cite{airnet}       & \nFivePubAirNetDnP/\nFivePubAirNetDnS{} & \nFivePubAirNetRainP/\nFivePubAirNetRainS{} & \nFivePubAirNetHazeP/\nFivePubAirNetHazeS{} & \nFivePubAirNetBlurP/\nFivePubAirNetBlurS{} & \nFivePubAirNetLowP/\nFivePubAirNetLowS{} & \nFivePubAirNetAvgP/\nFivePubAirNetAvgS \\
    IDR~\cite{idr}          & \best{\nFivePubIDRDnP}/\nFivePubIDRDnS{} & \nFivePubIDRRainP/\nFivePubIDRRainS{} & \nFivePubIDRHazeP/\nFivePubIDRHazeS{} & \nFivePubIDRBlurP/\nFivePubIDRBlurS{} & \nFivePubIDRLowP/\nFivePubIDRLowS{} & \nFivePubIDRAvgP/\nFivePubIDRAvgS \\
    AdaIR~\cite{adair} & \nFivePubAdaIRDnP/\nFivePubAdaIRDnS{} & \nFivePubAdaIRRainP/\nFivePubAdaIRRainS{} & \nFivePubAdaIRHazeP/\nFivePubAdaIRHazeS{} & \nFivePubAdaIRBlurP/\nFivePubAdaIRBlurS{} & \nFivePubAdaIRLowP/\nFivePubAdaIRLowS{} & \nFivePubAdaIRAvgP/\nFivePubAdaIRAvgS \\
    MoCE-IR~\cite{moce-ir} & \nFivePubMoCEIRDnP/\nFivePubMoCEIRDnS{} & \nFivePubMoCEIRRainP/\nFivePubMoCEIRRainS{} & \nFivePubMoCEIRHazeP/\nFivePubMoCEIRHazeS{} & \second{\nFivePubMoCEIRBlurP}/\nFivePubMoCEIRBlurS{} & \nFivePubMoCEIRLowP/\nFivePubMoCEIRLowS{} & \nFivePubMoCEIRAvgP/\nFivePubMoCEIRAvgS \\
    DFPIR~\cite{dfpir}$^{\ast}$ & \nFivePubDFPIRDnP/\nFivePubDFPIRDnS{} & \nFivePubDFPIRRainP/\nFivePubDFPIRRainS{} & \second{\nFivePubDFPIRHazeP}/\nFivePubDFPIRHazeS{} & \nFivePubDFPIRBlurP/\nFivePubDFPIRBlurS{} & \second{\nFivePubDFPIRLowP}/\nFivePubDFPIRLowS{} & \nFivePubDFPIRAvgP/\nFivePubDFPIRAvgS \\
    QuReC~\cite{qurec}\ddag & \second{\nFivePubQuReCDnP}/\nFivePubQuReCDnS{} & \second{\nFivePubQuReCRainP}/\nFivePubQuReCRainS{} & \best{\nFivePubQuReCHazeP}/\nFivePubQuReCHazeS{} & \best{\nFivePubQuReCBlurP}/\nFivePubQuReCBlurS{} & \best{\nFivePubQuReCLowP}/\nFivePubQuReCLowS{} & \best{\nFivePubQuReCAvgP}/\nFivePubQuReCAvgS \\
    \midrule
    Ours & \nFiveOursDnP/\nFiveOursDnS{} & \best{\nFiveOursRainP}/\nFiveOursRainS{} & \nFiveOursHazeP/\nFiveOursHazeS{} & \nFiveOursBlurP/\nFiveOursBlurS{} & \nFiveOursLowP/\nFiveOursLowS{} & \second{\nFiveOursAvgP}/\nFiveOursAvgS \\
    \bottomrule
  \end{tabular}
\end{table*}
Under the default request, the same five-task network that executes the one-to-any combinations of \cref{tab:five-o2a} reaches \nFiveOursAvgP\,dB average PSNR (\nFiveOursAvgS{} SSIM) across the five standard benchmarks (\cref{tab:fivetask}).
Our network ranks first on Rain100L (\nFiveOursRainP\,dB) and second in average PSNR behind QuReC~\cite{qurec} (\nFivePubQuReCAvgP\,dB), whose released code trains dehazing on the full OTS set rather than the 72{,}135-image subset, while outperforming text-guided DFPIR~\cite{dfpir} (\nFivePubDFPIRAvgP\,dB), MoCE-IR~\cite{moce-ir} (\nFivePubMoCEIRAvgP\,dB), and AdaIR~\cite{adair} (\nFivePubAdaIRAvgP\,dB).
As shown in the top rows of \cref{fig:five-vis}, our model leaves smaller residual errors than AdaIR and MoCE-IR on both Rain100L and LOL test images.

\subsection{Real-World Photographs}
\label{sec:supp-real}
On real-world photographs, we report both the default request and the request that specifies the single degradation type of each dataset (\cref{tab:real}).
Over the input, the default request improves PSNR by $+$\nRealSiddBlind\,dB on SIDD, $+$\nRealGtRainBlind\,dB on GT-Rain~\cite{gtrain}, and $+$\nRealNhHazeBlind{}, $+$\nRealOHazeBlind{}, and $+$\nRealDenseHazeBlind\,dB on NH-HAZE, O-HAZE, and Dense-Haze; specifying the single degradation type of each dataset matches the default request within $0.03$\,dB on noise and haze ($+$\nRealSiddAddr{}, $+$\nRealNhHazeAddr{}, $+$\nRealOHazeAddr{}, and $+$\nRealDenseHazeAddr\,dB) and gains $+$\nRealGtRainAddr\,dB on GT-Rain.

\begin{table}[t]
  \centering
  \caption{Quantitative results on real-world photographs (PSNR, dB). Default denotes the default request of all $K = 3$ types, and Specified denotes the request that specifies only the degradation type of the dataset.}
  \label{tab:real}
  \small
  \setlength{\tabcolsep}{4pt}
  \begin{tabular}{@{}ll ccc@{}}
    \toprule
    Dataset & Type & Input & Default & Specified \\
    \midrule
    SIDD & noise & \nRealSiddInP & \nRealSiddBlindP & \nRealSiddAddrP \\
    GT-Rain & rain & \nRealGtRainInP & \nRealGtRainBlindP & \nRealGtRainAddrP \\
    NH-HAZE & haze & \nRealNhHazeInP & \nRealNhHazeBlindP & \nRealNhHazeAddrP \\
    O-HAZE & haze & \nRealOHazeInP & \nRealOHazeBlindP & \nRealOHazeAddrP \\
    Dense-Haze & haze & \nRealDenseHazeInP & \nRealDenseHazeBlindP & \nRealDenseHazeAddrP \\
    \bottomrule
  \end{tabular}
\end{table}

\section{Additional Analysis and Discussion}
\label{sec:supp-analysis}

\subsection{Linear Directions in Blind Networks}
\label{sec:supp-lindir}
This section supports the observation in \cref{sec:obs} that linear projections on the first-stage skip-connection features of a pretrained blind network can suppress individual degradations.
In frozen pretrained AdaIR~\cite{adair}, after the per-channel spatial mean is removed, each degradation trace at the first encoder stage spans a $90\%$-energy subspace of \nObsRankMin--\nObsRankMax{} dimensions (\nObsRankDnFifteen{}, \nObsRankDnTwentyFive{}, and \nObsRankDnFifty{} for $\sigma = 15, 25$, and $50$, \nObsRankRain{} for rain, and \nObsRankHaze{} for haze).
Projecting these first-stage skip-connection features onto the orthogonal complement of the leading trace direction lowers restoration PSNR by \nObsCostRankOne\,dB (95\% CI [\nObsCostRankOneLo, \nObsCostRankOneHi]), compared with \nObsRandRankOne\,dB ([\nObsRandRankOneLo, \nObsRandRankOneHi]) for a random direction of the same rank across five seeds.
With two directions removed, the drops are \nObsCostRankTwo{} and \nObsRandRankTwo\,dB, respectively.
Pretrained blind networks therefore rely causally on a compact set of linear directions in their shallow skip-connection features, which are determined arbitrarily by training unless fixed in advance by a frame.

\subsection{Blur in the Five-Task Combinations}
\label{sec:supp-blur}
In the five-task one-to-any combinations (\cref{sec:supp-five-o2a}), selective execution succeeds on non-blur combinations and on motion blur paired with haze or rain (\cref{fig:five-vis}, bottom), but degrades when motion blur co-occurs with Gaussian noise or low light (\cref{fig:five-fail}).
Probing the first two encoder stages of our five-task model confirms that feature alignment itself remains intact: the motion blur trace concentrates $99.7\%$ and $98.3\%$ of its energy within the designated blur block at stages $1$ and $2$ (against $16.7\%$ by chance).
Instead, two distinct downstream factors govern blur + noise and blur + low light.

First, because GoPro~\cite{gopro} blurry frames are formed by averaging consecutive high-frame-rate sharp exposures, their sensor noise floor is reduced relative to individual sharp frames.
The network consequently learns the lower high-frequency noise floor as a shortcut cue for motion blur, and adding Gaussian noise attenuates the relative blur energy ratio $r_\text{blur}$ entering the latent gate, suppressing deblurring (\cref{fig:five-fail}, top).
\begin{figure}[!t]
  \centering
  \begin{tikzpicture}[inner sep=0pt, outer sep=0pt, font=\scriptsize]
    \pgfmathsetlengthmacro{\pw}{0.188\linewidth}
    \pgfmathsetlengthmacro{\gp}{0.006\linewidth}
    \pgfmathsetlengthmacro{\rh}{\pw+11pt}
    \foreach \p/\r in {BN/0, BL/1} {
      \foreach \k/\c in {input/0, rb_out/1, rb_gt/2, rab_out/3, rab_gt/4} {
        \node[anchor=north west] (\p\c) at ({\c*(\pw+\gp)}, {-\r*\rh}) {\includegraphics[width=\pw]{figures/failvis/\p_\k.png}};
      }
    }
    \node[anchor=south, rotate=90] at ($(BN0.west)+(-2pt,0)$) {blur + noise};
    \node[anchor=south, rotate=90] at ($(BL0.west)+(-2pt,0)$) {blur + low};
    \foreach \p/\o in {BN/noise, BL/low} {
      \node[anchor=south] at ($(\p0.north)+(0,1.5pt)$) {Input\strut};
      \node[anchor=south, text=figblue] at ($(\p1.north)+(0,1.5pt)$) {remove \{blur\}\strut};
      \node[anchor=south] at ($(\p2.north)+(0,1.5pt)$) {GT\strut};
      \node[anchor=south, text=figblue] at ($(\p3.north)+(0,1.5pt)$) {remove \{blur, \o\}\strut};
      \node[anchor=south] at ($(\p4.north)+(0,1.5pt)$) {GT\strut};
    }
  \end{tikzpicture}
  \caption{Challenging motion blur combinations in the five-task ($K = 5$) setting. Top: on blur + noise, additive noise masks the noise-free GoPro blur cue, leaving blur unremoved under $S = \{\text{blur}\}$ and $S = \{\text{blur}, \text{noise}\}$. Bottom: on blur + low light, the edge difference between blurry and sharp low-light targets is small relative to exposure variations. Each GT shows the target for the preceding request (partial removal in column 3, full removal in column 5), and panels retaining low light (bottom row, first three columns) are shown with display gamma $2.2$.}
  \label{fig:five-fail}
  \vspace{0.4em}
  \captionof{table}{Diagnostic analysis of motion blur combinations in the five-task ($K = 5$) setting under exposure-matched blur noise (IER at 1\,dB per combination and overall $\text{IER}_\text{partial}$). Columns list the present degradations (top) and the removed subset (second row). \emph{Noise-aug.}\ augments GoPro training pairs with synthetic noise and rain to test the noise-free blur shortcut.}
  \label{tab:blur-ana}
  \footnotesize
  \setlength{\tabcolsep}{1.5pt}
  \begin{tabular}{@{}l c cc cc c c c@{}}
    \toprule
    & blur & \multicolumn{2}{c}{blur + noise} & \multicolumn{2}{c}{blur + rain} & blur + haze & blur + low & \\
    \cmidrule(lr){2-2}\cmidrule(lr){3-4}\cmidrule(lr){5-6}\cmidrule(lr){7-7}\cmidrule(lr){8-8}
    Model & blur & blur & both & blur & both & blur & both & overall \\
    \midrule
    Ours & \nBlurAnaBaseBlur & \nBlurAnaBaseNoiseBlurB & \nBlurAnaBaseNoiseBlurBoth & \nBlurAnaBaseRainBlurB & \nBlurAnaBaseRainBlurBoth & \nBlurAnaBaseHazeBlurB & \nBlurAnaBaseBlurLowBoth & \nBlurAnaBaseHybrid \\
    Noise-aug. & \nBlurAnaVarBlur & \nBlurAnaVarNoiseBlurB & \nBlurAnaVarNoiseBlurBoth & \nBlurAnaVarRainBlurB & \nBlurAnaVarRainBlurBoth & \nBlurAnaVarHazeBlurB & \nBlurAnaVarBlurLowBoth & \nBlurAnaVarHybrid \\
    \bottomrule
  \end{tabular}
\end{figure}
To verify this diagnosis, we train a diagnostic variant (\emph{Noise-aug.}\ in \cref{tab:blur-ana}) that augments GoPro training pairs with synthetic noise and rain layers and evaluate blur combinations under exposure-matched noise.
As shown in \cref{tab:blur-ana}, suppressing the noise-free shortcut raises blur + noise execution from \nBlurAnaBaseNoiseBlurB{} and \nBlurAnaBaseNoiseBlurBoth{} to \nBlurAnaVarNoiseBlurB{} and \nBlurAnaVarNoiseBlurBoth{} and blur + rain from \nBlurAnaBaseRainBlurBoth{} to \nBlurAnaVarRainBlurBoth{}.
Because this trades off single-degradation blur (\nBlurAnaBaseBlur{} to \nBlurAnaVarBlur{}) while leaving overall $\text{IER}_\text{partial}$ nearly unchanged (\nBlurAnaBaseHybrid{} vs.\ \nBlurAnaVarHybrid{}), we retain our primary five-task model and report \emph{Noise-aug.}\ strictly as a diagnostic confirmation.

Second, when motion blur co-occurs with low light, the high-frequency edge difference between blurry and sharp targets has a median RMS amplitude of $4.24/255$ in an image of mean intensity $16.3/255$.
Under PSNR scoring, this fine edge difference is dominated by small exposure variations, so neither model separates the deblurred low-light target at a 1\,dB margin (\nBlurAnaBaseBlurLowBoth{} and \nBlurAnaVarBlurLowBoth{} in \cref{tab:blur-ana}; \cref{fig:five-fail}, bottom).

\end{document}

%% file: preamble.tex
\usepackage{multirow}
\usepackage{colortbl}

\usepackage{pgfplots}
\pgfplotsset{compat=1.18}
\pgfplotsset{xticklabel={\pgfmathprintnumber[assume math mode=true]{\tick}}, yticklabel={\pgfmathprintnumber[assume math mode=true]{\tick}}}
\usetikzlibrary{calc,arrows.meta,decorations.pathreplacing,positioning}
\definecolor{figblue}{HTML}{1F5FA8}
\definecolor{figred}{HTML}{D6604D}
\definecolor{figgray}{HTML}{6E6E6E}
\usepackage{indentfirst}

\AtEndPreamble{\crefname{equation}{Eq.}{Eqs.}\Crefname{equation}{Equation}{Equations}%
  \crefname{figure}{Fig.}{Figs.}\Crefname{figure}{Figure}{Figures}}

\newcommand{\best}[1]{\textbf{#1}}
\newcommand{\second}[1]{\underline{#1}}
\newcommand{\runin}[1]{\par\noindent\textbf{#1}}

%% file: numbers.tex
\newcommand{\nStdPubBRDNetDnFifteenP}{32.26}
\newcommand{\nStdPubBRDNetDnFifteenS}{0.898}
\newcommand{\nStdPubBRDNetDnTwentyFiveP}{29.76}
\newcommand{\nStdPubBRDNetDnTwentyFiveS}{0.836}
\newcommand{\nStdPubBRDNetDnFiftyP}{26.34}
\newcommand{\nStdPubBRDNetDnFiftyS}{0.693}
\newcommand{\nStdPubBRDNetRainP}{27.42}
\newcommand{\nStdPubBRDNetRainS}{0.895}
\newcommand{\nStdPubBRDNetHazeP}{23.23}
\newcommand{\nStdPubBRDNetHazeS}{0.895}
\newcommand{\nStdPubBRDNetAvgP}{27.80}
\newcommand{\nStdPubBRDNetAvgS}{0.843}
\newcommand{\nStdPubLPNetDnFifteenP}{26.47}
\newcommand{\nStdPubLPNetDnFifteenS}{0.778}
\newcommand{\nStdPubLPNetDnTwentyFiveP}{24.77}
\newcommand{\nStdPubLPNetDnTwentyFiveS}{0.748}
\newcommand{\nStdPubLPNetDnFiftyP}{21.26}
\newcommand{\nStdPubLPNetDnFiftyS}{0.552}
\newcommand{\nStdPubLPNetRainP}{24.88}
\newcommand{\nStdPubLPNetRainS}{0.784}
\newcommand{\nStdPubLPNetHazeP}{20.84}
\newcommand{\nStdPubLPNetHazeS}{0.828}
\newcommand{\nStdPubLPNetAvgP}{23.64}
\newcommand{\nStdPubLPNetAvgS}{0.738}
\newcommand{\nStdPubFDGANDnFifteenP}{30.25}
\newcommand{\nStdPubFDGANDnFifteenS}{0.910}
\newcommand{\nStdPubFDGANDnTwentyFiveP}{28.81}
\newcommand{\nStdPubFDGANDnTwentyFiveS}{0.868}
\newcommand{\nStdPubFDGANDnFiftyP}{26.43}
\newcommand{\nStdPubFDGANDnFiftyS}{0.776}
\newcommand{\nStdPubFDGANRainP}{29.89}
\newcommand{\nStdPubFDGANRainS}{0.933}
\newcommand{\nStdPubFDGANHazeP}{24.71}
\newcommand{\nStdPubFDGANHazeS}{0.929}
\newcommand{\nStdPubFDGANAvgP}{28.02}
\newcommand{\nStdPubFDGANAvgS}{0.883}
\newcommand{\nStdPubMPRNetDnFifteenP}{33.54}
\newcommand{\nStdPubMPRNetDnFifteenS}{0.927}
\newcommand{\nStdPubMPRNetDnTwentyFiveP}{30.89}
\newcommand{\nStdPubMPRNetDnTwentyFiveS}{0.880}
\newcommand{\nStdPubMPRNetDnFiftyP}{27.56}
\newcommand{\nStdPubMPRNetDnFiftyS}{0.779}
\newcommand{\nStdPubMPRNetRainP}{33.57}
\newcommand{\nStdPubMPRNetRainS}{0.954}
\newcommand{\nStdPubMPRNetHazeP}{25.28}
\newcommand{\nStdPubMPRNetHazeS}{0.955}
\newcommand{\nStdPubMPRNetAvgP}{30.17}
\newcommand{\nStdPubMPRNetAvgS}{0.899}
\newcommand{\nStdPubDLDnFifteenP}{33.05}
\newcommand{\nStdPubDLDnFifteenS}{0.914}
\newcommand{\nStdPubDLDnTwentyFiveP}{30.41}
\newcommand{\nStdPubDLDnTwentyFiveS}{0.861}
\newcommand{\nStdPubDLDnFiftyP}{26.90}
\newcommand{\nStdPubDLDnFiftyS}{0.740}
\newcommand{\nStdPubDLRainP}{32.62}
\newcommand{\nStdPubDLRainS}{0.931}
\newcommand{\nStdPubDLHazeP}{26.92}
\newcommand{\nStdPubDLHazeS}{0.931}
\newcommand{\nStdPubDLAvgP}{29.98}
\newcommand{\nStdPubDLAvgS}{0.876}
\newcommand{\nStdPubAirNetDnFifteenP}{33.92}
\newcommand{\nStdPubAirNetDnFifteenS}{0.933}
\newcommand{\nStdPubAirNetDnTwentyFiveP}{31.26}
\newcommand{\nStdPubAirNetDnTwentyFiveS}{0.888}
\newcommand{\nStdPubAirNetDnFiftyP}{28.00}
\newcommand{\nStdPubAirNetDnFiftyS}{0.797}
\newcommand{\nStdPubAirNetRainP}{34.90}
\newcommand{\nStdPubAirNetRainS}{0.968}
\newcommand{\nStdPubAirNetHazeP}{27.94}
\newcommand{\nStdPubAirNetHazeS}{0.962}
\newcommand{\nStdPubAirNetAvgP}{31.20}
\newcommand{\nStdPubAirNetAvgS}{0.910}
\newcommand{\nStdPubPromptIRDnFifteenP}{33.98}
\newcommand{\nStdPubPromptIRDnFifteenS}{0.933}
\newcommand{\nStdPubPromptIRDnTwentyFiveP}{31.31}
\newcommand{\nStdPubPromptIRDnTwentyFiveS}{0.888}
\newcommand{\nStdPubPromptIRDnFiftyP}{28.06}
\newcommand{\nStdPubPromptIRDnFiftyS}{0.799}
\newcommand{\nStdPubPromptIRRainP}{36.37}
\newcommand{\nStdPubPromptIRRainS}{0.972}
\newcommand{\nStdPubPromptIRHazeP}{30.58}
\newcommand{\nStdPubPromptIRHazeS}{0.974}
\newcommand{\nStdPubPromptIRAvgP}{32.06}
\newcommand{\nStdPubPromptIRAvgS}{0.913}
\newcommand{\nStdPubAdaIRDnFifteenP}{34.12}
\newcommand{\nStdPubAdaIRDnFifteenS}{0.935}
\newcommand{\nStdPubAdaIRDnTwentyFiveP}{31.45}
\newcommand{\nStdPubAdaIRDnTwentyFiveS}{0.892}
\newcommand{\nStdPubAdaIRDnFiftyP}{28.19}
\newcommand{\nStdPubAdaIRDnFiftyS}{0.802}
\newcommand{\nStdPubAdaIRRainP}{38.64}
\newcommand{\nStdPubAdaIRRainS}{0.983}
\newcommand{\nStdPubAdaIRHazeP}{31.06}
\newcommand{\nStdPubAdaIRHazeS}{0.980}
\newcommand{\nStdPubAdaIRAvgP}{32.69}
\newcommand{\nStdPubAdaIRAvgS}{0.918}
\newcommand{\nFivePubNAFNetDnP}{31.02}
\newcommand{\nFivePubNAFNetDnS}{0.883}
\newcommand{\nFivePubNAFNetRainP}{35.56}
\newcommand{\nFivePubNAFNetRainS}{0.967}
\newcommand{\nFivePubNAFNetHazeP}{25.23}
\newcommand{\nFivePubNAFNetHazeS}{0.939}
\newcommand{\nFivePubNAFNetBlurP}{26.53}
\newcommand{\nFivePubNAFNetBlurS}{0.808}
\newcommand{\nFivePubNAFNetLowP}{20.49}
\newcommand{\nFivePubNAFNetLowS}{0.809}
\newcommand{\nFivePubNAFNetAvgP}{27.76}
\newcommand{\nFivePubNAFNetAvgS}{0.881}
\newcommand{\nFivePubHINetDnP}{31.00}
\newcommand{\nFivePubHINetDnS}{0.881}
\newcommand{\nFivePubHINetRainP}{35.67}
\newcommand{\nFivePubHINetRainS}{0.969}
\newcommand{\nFivePubHINetHazeP}{24.74}
\newcommand{\nFivePubHINetHazeS}{0.937}
\newcommand{\nFivePubHINetBlurP}{26.12}
\newcommand{\nFivePubHINetBlurS}{0.788}
\newcommand{\nFivePubHINetLowP}{19.47}
\newcommand{\nFivePubHINetLowS}{0.800}
\newcommand{\nFivePubHINetAvgP}{27.40}
\newcommand{\nFivePubHINetAvgS}{0.875}
\newcommand{\nFivePubMPRNetDnP}{31.35}
\newcommand{\nFivePubMPRNetDnS}{0.889}
\newcommand{\nFivePubMPRNetRainP}{38.16}
\newcommand{\nFivePubMPRNetRainS}{0.981}
\newcommand{\nFivePubMPRNetHazeP}{24.27}
\newcommand{\nFivePubMPRNetHazeS}{0.937}
\newcommand{\nFivePubMPRNetBlurP}{26.87}
\newcommand{\nFivePubMPRNetBlurS}{0.823}
\newcommand{\nFivePubMPRNetLowP}{20.84}
\newcommand{\nFivePubMPRNetLowS}{0.824}
\newcommand{\nFivePubMPRNetAvgP}{28.27}
\newcommand{\nFivePubMPRNetAvgS}{0.890}
\newcommand{\nFivePubDGUNetDnP}{31.10}
\newcommand{\nFivePubDGUNetDnS}{0.883}
\newcommand{\nFivePubDGUNetRainP}{36.62}
\newcommand{\nFivePubDGUNetRainS}{0.971}
\newcommand{\nFivePubDGUNetHazeP}{24.78}
\newcommand{\nFivePubDGUNetHazeS}{0.940}
\newcommand{\nFivePubDGUNetBlurP}{27.25}
\newcommand{\nFivePubDGUNetBlurS}{0.837}
\newcommand{\nFivePubDGUNetLowP}{21.87}
\newcommand{\nFivePubDGUNetLowS}{0.823}
\newcommand{\nFivePubDGUNetAvgP}{28.32}
\newcommand{\nFivePubDGUNetAvgS}{0.891}
\newcommand{\nFivePubMIRNetVTwoDnP}{30.97}
\newcommand{\nFivePubMIRNetVTwoDnS}{0.881}
\newcommand{\nFivePubMIRNetVTwoRainP}{33.89}
\newcommand{\nFivePubMIRNetVTwoRainS}{0.954}
\newcommand{\nFivePubMIRNetVTwoHazeP}{24.03}
\newcommand{\nFivePubMIRNetVTwoHazeS}{0.927}
\newcommand{\nFivePubMIRNetVTwoBlurP}{26.30}
\newcommand{\nFivePubMIRNetVTwoBlurS}{0.799}
\newcommand{\nFivePubMIRNetVTwoLowP}{21.52}
\newcommand{\nFivePubMIRNetVTwoLowS}{0.815}
\newcommand{\nFivePubMIRNetVTwoAvgP}{27.34}
\newcommand{\nFivePubMIRNetVTwoAvgS}{0.875}
\newcommand{\nFivePubSwinIRDnP}{30.59}
\newcommand{\nFivePubSwinIRDnS}{0.868}
\newcommand{\nFivePubSwinIRRainP}{30.78}
\newcommand{\nFivePubSwinIRRainS}{0.923}
\newcommand{\nFivePubSwinIRHazeP}{21.50}
\newcommand{\nFivePubSwinIRHazeS}{0.891}
\newcommand{\nFivePubSwinIRBlurP}{24.52}
\newcommand{\nFivePubSwinIRBlurS}{0.773}
\newcommand{\nFivePubSwinIRLowP}{17.81}
\newcommand{\nFivePubSwinIRLowS}{0.723}
\newcommand{\nFivePubSwinIRAvgP}{25.04}
\newcommand{\nFivePubSwinIRAvgS}{0.835}
\newcommand{\nFivePubRestormerDnP}{31.49}
\newcommand{\nFivePubRestormerDnS}{0.884}
\newcommand{\nFivePubRestormerRainP}{34.81}
\newcommand{\nFivePubRestormerRainS}{0.962}
\newcommand{\nFivePubRestormerHazeP}{24.09}
\newcommand{\nFivePubRestormerHazeS}{0.927}
\newcommand{\nFivePubRestormerBlurP}{27.22}
\newcommand{\nFivePubRestormerBlurS}{0.829}
\newcommand{\nFivePubRestormerLowP}{20.41}
\newcommand{\nFivePubRestormerLowS}{0.806}
\newcommand{\nFivePubRestormerAvgP}{27.60}
\newcommand{\nFivePubRestormerAvgS}{0.881}
\newcommand{\nFivePubDLDnP}{23.09}
\newcommand{\nFivePubDLDnS}{0.745}
\newcommand{\nFivePubDLRainP}{21.96}
\newcommand{\nFivePubDLRainS}{0.762}
\newcommand{\nFivePubDLHazeP}{20.54}
\newcommand{\nFivePubDLHazeS}{0.826}
\newcommand{\nFivePubDLBlurP}{19.86}
\newcommand{\nFivePubDLBlurS}{0.672}
\newcommand{\nFivePubDLLowP}{19.83}
\newcommand{\nFivePubDLLowS}{0.712}
\newcommand{\nFivePubDLAvgP}{21.05}
\newcommand{\nFivePubDLAvgS}{0.743}
\newcommand{\nFivePubTransweatherDnP}{29.00}
\newcommand{\nFivePubTransweatherDnS}{0.841}
\newcommand{\nFivePubTransweatherRainP}{29.43}
\newcommand{\nFivePubTransweatherRainS}{0.905}
\newcommand{\nFivePubTransweatherHazeP}{21.32}
\newcommand{\nFivePubTransweatherHazeS}{0.885}
\newcommand{\nFivePubTransweatherBlurP}{25.12}
\newcommand{\nFivePubTransweatherBlurS}{0.757}
\newcommand{\nFivePubTransweatherLowP}{21.21}
\newcommand{\nFivePubTransweatherLowS}{0.792}
\newcommand{\nFivePubTransweatherAvgP}{25.22}
\newcommand{\nFivePubTransweatherAvgS}{0.836}
\newcommand{\nFivePubTAPEDnP}{30.18}
\newcommand{\nFivePubTAPEDnS}{0.855}
\newcommand{\nFivePubTAPERainP}{29.67}
\newcommand{\nFivePubTAPERainS}{0.904}
\newcommand{\nFivePubTAPEHazeP}{22.16}
\newcommand{\nFivePubTAPEHazeS}{0.861}
\newcommand{\nFivePubTAPEBlurP}{24.47}
\newcommand{\nFivePubTAPEBlurS}{0.763}
\newcommand{\nFivePubTAPELowP}{18.97}
\newcommand{\nFivePubTAPELowS}{0.621}
\newcommand{\nFivePubTAPEAvgP}{25.09}
\newcommand{\nFivePubTAPEAvgS}{0.801}
\newcommand{\nFivePubAirNetDnP}{30.91}
\newcommand{\nFivePubAirNetDnS}{0.882}
\newcommand{\nFivePubAirNetRainP}{32.98}
\newcommand{\nFivePubAirNetRainS}{0.951}
\newcommand{\nFivePubAirNetHazeP}{21.04}
\newcommand{\nFivePubAirNetHazeS}{0.884}
\newcommand{\nFivePubAirNetBlurP}{24.35}
\newcommand{\nFivePubAirNetBlurS}{0.781}
\newcommand{\nFivePubAirNetLowP}{18.18}
\newcommand{\nFivePubAirNetLowS}{0.735}
\newcommand{\nFivePubAirNetAvgP}{25.49}
\newcommand{\nFivePubAirNetAvgS}{0.846}
\newcommand{\nFivePubIDRDnP}{31.60}
\newcommand{\nFivePubIDRDnS}{0.887}
\newcommand{\nFivePubIDRRainP}{35.63}
\newcommand{\nFivePubIDRRainS}{0.965}
\newcommand{\nFivePubIDRHazeP}{25.24}
\newcommand{\nFivePubIDRHazeS}{0.943}
\newcommand{\nFivePubIDRBlurP}{27.87}
\newcommand{\nFivePubIDRBlurS}{0.846}
\newcommand{\nFivePubIDRLowP}{21.34}
\newcommand{\nFivePubIDRLowS}{0.826}
\newcommand{\nFivePubIDRAvgP}{28.34}
\newcommand{\nFivePubIDRAvgS}{0.893}
\newcommand{\nFivePubAdaIRDnP}{31.35}
\newcommand{\nFivePubAdaIRDnS}{0.889}
\newcommand{\nFivePubAdaIRRainP}{38.02}
\newcommand{\nFivePubAdaIRRainS}{0.981}
\newcommand{\nFivePubAdaIRHazeP}{30.53}
\newcommand{\nFivePubAdaIRHazeS}{0.978}
\newcommand{\nFivePubAdaIRBlurP}{28.12}
\newcommand{\nFivePubAdaIRBlurS}{0.858}
\newcommand{\nFivePubAdaIRLowP}{23.00}
\newcommand{\nFivePubAdaIRLowS}{0.845}
\newcommand{\nFivePubAdaIRAvgP}{30.20}
\newcommand{\nFivePubAdaIRAvgS}{0.910}
\newcommand{\nStdOursDnFifteenP}{34.21}
\newcommand{\nStdOursDnTwentyFiveP}{31.55}
\newcommand{\nStdOursDnFiftyP}{28.29}
\newcommand{\nStdOursRainP}{39.21}
\newcommand{\nStdOursHazeP}{32.05}
\newcommand{\nStdOursAvgP}{33.06}
\newcommand{\nStdOursDnFifteenS}{0.937}
\newcommand{\nStdOursDnTwentyFiveS}{0.894}
\newcommand{\nStdOursDnFiftyS}{0.807}
\newcommand{\nStdOursRainS}{0.985}
\newcommand{\nStdOursHazeS}{0.983}
\newcommand{\nStdOursAvgS}{0.921}
\newcommand{\nStdOursNoHazeAvgP}{33.31}
\newcommand{\nStdPubQuReCNoHazeAvgP}{33.25}
\newcommand{\nFiveOursDnP}{31.53}
\newcommand{\nFiveOursRainP}{39.36}
\newcommand{\nFiveOursHazeP}{30.96}
\newcommand{\nFiveOursBlurP}{28.76}
\newcommand{\nFiveOursLowP}{23.32}
\newcommand{\nFiveOursAvgP}{30.79}
\newcommand{\nFiveOursDnS}{0.893}
\newcommand{\nFiveOursRainS}{0.986}
\newcommand{\nFiveOursHazeS}{0.981}
\newcommand{\nFiveOursBlurS}{0.873}
\newcommand{\nFiveOursLowS}{0.857}
\newcommand{\nFiveOursAvgS}{0.918}
\newcommand{\nFiveOtaOursHalf}{0.571}
\newcommand{\nFiveOtaOursOne}{0.498}
\newcommand{\nFiveOtaOursTwo}{0.394}
\newcommand{\nFiveOtaOursLayerOne}{0.869}
\newcommand{\nFiveOtaOursLayerTwo}{0.666}
\newcommand{\nFiveOtaOursLayerThree}{0.536}
\newcommand{\nFiveOtaOursLayerFour}{0.405}
\newcommand{\nFiveOtaOursLayerFive}{0.246}
\newcommand{\nFiveOtaOursAbsent}{0.978}
\newcommand{\nFiveOtaCeilIgnore}{0.188}
\newcommand{\nFiveAioResMaxRain}{10}
\newcommand{\nFiveAioResMaxLow}{38}
\newcommand{\nBlurAnaBaseBlur}{0.65}
\newcommand{\nBlurAnaBaseNoiseBlurB}{0.00}
\newcommand{\nBlurAnaBaseNoiseBlurBoth}{0.00}
\newcommand{\nBlurAnaBaseRainBlurB}{0.20}
\newcommand{\nBlurAnaBaseRainBlurBoth}{0.18}
\newcommand{\nBlurAnaBaseHazeBlurB}{0.59}
\newcommand{\nBlurAnaBaseBlurLowBoth}{0.00}
\newcommand{\nBlurAnaVarBlur}{0.49}
\newcommand{\nBlurAnaVarNoiseBlurB}{0.20}
\newcommand{\nBlurAnaVarNoiseBlurBoth}{0.26}
\newcommand{\nBlurAnaVarRainBlurB}{0.15}
\newcommand{\nBlurAnaVarRainBlurBoth}{0.28}
\newcommand{\nBlurAnaVarHazeBlurB}{0.46}
\newcommand{\nBlurAnaVarBlurLowBoth}{0.00}
\newcommand{\nBlurAnaBaseHybrid}{0.401}
\newcommand{\nBlurAnaVarHybrid}{0.405}
\newcommand{\nAttribNoExpHalf}{0.398}
\newcommand{\nAttribNoExpOne}{0.383}
\newcommand{\nAttribNoExpTwo}{0.363}
\newcommand{\nAttribOursHalf}{0.886}
\newcommand{\nAttribOursOne}{0.848}
\newcommand{\nAttribOursTwo}{0.755}
\newcommand{\nAttribProjHalf}{0.886}
\newcommand{\nAttribProjOne}{0.848}
\newcommand{\nAttribProjTwo}{0.755}
\newcommand{\nAttribGateHalf}{0.000}
\newcommand{\nAttribGateOne}{0.000}
\newcommand{\nAttribGateTwo}{0.000}
\newcommand{\nAttribNoTrunkHalf}{0.490}
\newcommand{\nAttribNoTrunkOne}{0.475}
\newcommand{\nAttribNoTrunkTwo}{0.442}
\newcommand{\nAttribNoGateHalf}{0.062}
\newcommand{\nAttribNoGateOne}{0.037}
\newcommand{\nAttribNoGateTwo}{0.023}
\newcommand{\nNoGateDnFifteenP}{14.55}
\newcommand{\nAttribPinnedHalf}{0.351}
\newcommand{\nAttribPinnedOne}{0.328}
\newcommand{\nAttribPinnedTwo}{0.289}
\newcommand{\nProtCeilIgnore}{0.368}
\newcommand{\nCapNoExpLayerOne}{0.869}
\newcommand{\nCapNoExpLayerTwo}{0.367}
\newcommand{\nCapNoExpLayerThree}{0.195}
\newcommand{\nCapNoExpNonoise}{0.465}
\newcommand{\nCapNoExpAbsent}{0.829}
\newcommand{\nCapOursLayerOne}{0.983}
\newcommand{\nCapOursLayerTwo}{0.900}
\newcommand{\nCapOursLayerThree}{0.724}
\newcommand{\nCapOursNonoise}{0.923}
\newcommand{\nCapOursAbsent}{0.912}
\newcommand{\nSelNoExpNRDn}{31.80}
\newcommand{\nSelNoExpNRDr}{27.35}
\newcommand{\nSelNoExpNHDn}{28.00}
\newcommand{\nSelNoExpNHDh}{16.57}
\newcommand{\nSelNoExpRHDr}{34.92}
\newcommand{\nSelNoExpRHDh}{16.90}
\newcommand{\nSelNoExpAvgFirst}{31.58}
\newcommand{\nSelNoExpAvgSecond}{20.28}
\newcommand{\nSelNoExpTriSingle}{27.10}
\newcommand{\nSelNoExpTriDouble}{18.50}
\newcommand{\nSelOursNRDn}{30.77}
\newcommand{\nSelOursNRDr}{32.85}
\newcommand{\nSelOursNHDn}{34.47}
\newcommand{\nSelOursNHDh}{27.85}
\newcommand{\nSelOursRHDr}{42.36}
\newcommand{\nSelOursRHDh}{31.38}
\newcommand{\nSelOursAvgFirst}{35.87}
\newcommand{\nSelOursAvgSecond}{30.70}
\newcommand{\nSelOursTriSingle}{32.56}
\newcommand{\nSelOursTriDouble}{28.22}
\newcommand{\nCureSelLowHazeFirstOneRestore}{20.89}
\newcommand{\nCureSelLowHazeFirstCure}{30.61}
\newcommand{\nCureSelLowHazeSecondOneRestore}{22.56}
\newcommand{\nCureSelLowHazeSecondCure}{35.50}
\newcommand{\nCureSelLowRainFirstOneRestore}{24.67}
\newcommand{\nCureSelLowRainFirstCure}{26.74}
\newcommand{\nCureSelLowRainSecondOneRestore}{28.76}
\newcommand{\nCureSelLowRainSecondCure}{36.37}
\newcommand{\nCureSelLowSnowFirstOneRestore}{23.42}
\newcommand{\nCureSelLowSnowFirstCure}{26.68}
\newcommand{\nCureSelLowSnowSecondOneRestore}{27.53}
\newcommand{\nCureSelLowSnowSecondCure}{34.30}
\newcommand{\nCureSelHazeRainFirstOneRestore}{27.73}
\newcommand{\nCureSelHazeRainFirstCure}{33.01}
\newcommand{\nCureSelHazeRainSecondOneRestore}{34.69}
\newcommand{\nCureSelHazeRainSecondCure}{40.30}
\newcommand{\nCureSelHazeSnowFirstOneRestore}{25.56}
\newcommand{\nCureSelHazeSnowFirstCure}{33.13}
\newcommand{\nCureSelHazeSnowSecondOneRestore}{31.61}
\newcommand{\nCureSelHazeSnowSecondCure}{37.81}
\newcommand{\nCureSelAvgFirstOneRestore}{24.45}
\newcommand{\nCureSelAvgFirstCure}{30.03}
\newcommand{\nCureSelAvgSecondOneRestore}{29.03}
\newcommand{\nCureSelAvgSecondCure}{36.86}
\newcommand{\nCureTriDoubleOneRestore}{21.81}
\newcommand{\nCureTriDoubleCure}{26.21}
\newcommand{\nCureTriSingleOneRestore}{24.69}
\newcommand{\nCureTriSingleCure}{31.99}
\newcommand{\nCureKeptOneRestore}{53.33}
\newcommand{\nCureKeptCure}{93.44}
\newcommand{\nCureIdOneRestore}{23.78}
\newcommand{\nCureIdCure}{57.05}
\newcommand{\nCureFullOneRestore}{27.74}
\newcommand{\nCureFullCure}{28.28}
\newcommand{\nCureGateMaxDiff}{0.08}
\newcommand{\nCureFullOurs}{30.99}
\newcommand{\nCureSelLowHazeFirstOurs}{30.93}
\newcommand{\nCureSelLowHazeSecondOurs}{33.21}
\newcommand{\nCureSelLowRainFirstOurs}{27.26}
\newcommand{\nCureSelLowRainSecondOurs}{38.86}
\newcommand{\nCureSelLowSnowFirstOurs}{27.21}
\newcommand{\nCureSelLowSnowSecondOurs}{36.64}
\newcommand{\nCureSelHazeRainFirstOurs}{34.63}
\newcommand{\nCureSelHazeRainSecondOurs}{42.77}
\newcommand{\nCureSelHazeSnowFirstOurs}{34.99}
\newcommand{\nCureSelHazeSnowSecondOurs}{40.82}
\newcommand{\nCureSelAvgFirstOurs}{31.00}
\newcommand{\nCureSelAvgSecondOurs}{38.46}
\newcommand{\nCureTriDoubleOurs}{28.81}
\newcommand{\nCureTriSingleOurs}{33.87}
\newcommand{\nCureIdOurs}{49.99}
\newcommand{\nCureKeptOurs}{92.25}
\newcommand{\nCureAbsentOurs}{99.75}
\newcommand{\nCureAbsentThr}{35}
\newcommand{\nCapvisResMaxRain}{9}
\newcommand{\nCapvisResMaxSnow}{10}
\newcommand{\nCapvisResMaxLow}{25}
\newcommand{\nAioResMaxRain}{31}
\newcommand{\nAioResMaxHaze}{20}
\newcommand{\nAlignOwnBoth}{0.968}
\newcommand{\nAlignContentBoth}{0.027}
\newcommand{\nAlignOwnNoIn}{0.021}
\newcommand{\nAlignContentNoOut}{0.963}
\newcommand{\nRealSiddBlind}{0.168}
\newcommand{\nRealSiddAddr}{0.151}
\newcommand{\nRealGtRainBlind}{1.817}
\newcommand{\nRealGtRainAddr}{0.026}
\newcommand{\nRealNhHazeBlind}{0.677}
\newcommand{\nRealNhHazeAddr}{0.668}
\newcommand{\nRealOHazeBlind}{2.467}
\newcommand{\nRealOHazeAddr}{2.491}
\newcommand{\nRealDenseHazeBlind}{2.012}
\newcommand{\nRealDenseHazeAddr}{2.007}
\newcommand{\nRealSiddInP}{23.66}
\newcommand{\nRealSiddBlindP}{23.83}
\newcommand{\nRealSiddAddrP}{23.81}
\newcommand{\nRealGtRainInP}{19.50}
\newcommand{\nRealGtRainBlindP}{21.32}
\newcommand{\nRealGtRainAddrP}{19.53}
\newcommand{\nRealNhHazeInP}{11.58}
\newcommand{\nRealNhHazeBlindP}{12.26}
\newcommand{\nRealNhHazeAddrP}{12.25}
\newcommand{\nRealOHazeInP}{13.82}
\newcommand{\nRealOHazeBlindP}{16.29}
\newcommand{\nRealOHazeAddrP}{16.32}
\newcommand{\nRealDenseHazeInP}{9.65}
\newcommand{\nRealDenseHazeBlindP}{11.66}
\newcommand{\nRealDenseHazeAddrP}{11.66}
\newcommand{\nCapOursCiLo}{0.780}
\newcommand{\nCapOursCiHi}{0.908}
\newcommand{\nCapOrderA}{0.858}
\newcommand{\nCapOrderB}{0.875}
\newcommand{\nCapOrderC}{0.883}
\newcommand{\nCapEmptyLo}{60.5}
\newcommand{\nCapEmptyHi}{73.7}
\newcommand{\nCapInterpLo}{6.5}
\newcommand{\nCapInterpHi}{9.4}
\newcommand{\nStdPubMoCEIRDnFifteenP}{34.11}
\newcommand{\nStdPubMoCEIRDnFifteenS}{0.932}
\newcommand{\nStdPubMoCEIRDnTwentyFiveP}{31.45}
\newcommand{\nStdPubMoCEIRDnTwentyFiveS}{0.888}
\newcommand{\nStdPubMoCEIRDnFiftyP}{28.18}
\newcommand{\nStdPubMoCEIRDnFiftyS}{0.800}
\newcommand{\nStdPubMoCEIRRainP}{38.57}
\newcommand{\nStdPubMoCEIRRainS}{0.984}
\newcommand{\nStdPubMoCEIRHazeP}{31.34}
\newcommand{\nStdPubMoCEIRHazeS}{0.979}
\newcommand{\nStdPubMoCEIRAvgP}{32.73}
\newcommand{\nStdPubMoCEIRAvgS}{0.917}
\newcommand{\nStdPubDFPIRDnFifteenP}{34.14}
\newcommand{\nStdPubDFPIRDnFifteenS}{0.935}
\newcommand{\nStdPubDFPIRDnTwentyFiveP}{31.47}
\newcommand{\nStdPubDFPIRDnTwentyFiveS}{0.893}
\newcommand{\nStdPubDFPIRDnFiftyP}{28.25}
\newcommand{\nStdPubDFPIRDnFiftyS}{0.806}
\newcommand{\nStdPubDFPIRRainP}{38.65}
\newcommand{\nStdPubDFPIRRainS}{0.982}
\newcommand{\nStdPubDFPIRHazeP}{31.87}
\newcommand{\nStdPubDFPIRHazeS}{0.980}
\newcommand{\nStdPubDFPIRAvgP}{32.88}
\newcommand{\nStdPubDFPIRAvgS}{0.919}
\newcommand{\nStdPubInstructIRDnFifteenP}{34.15}
\newcommand{\nStdPubInstructIRDnFifteenS}{0.933}
\newcommand{\nStdPubInstructIRDnTwentyFiveP}{31.52}
\newcommand{\nStdPubInstructIRDnTwentyFiveS}{0.890}
\newcommand{\nStdPubInstructIRDnFiftyP}{28.30}
\newcommand{\nStdPubInstructIRDnFiftyS}{0.804}
\newcommand{\nStdPubInstructIRRainP}{37.98}
\newcommand{\nStdPubInstructIRRainS}{0.978}
\newcommand{\nStdPubInstructIRHazeP}{30.22}
\newcommand{\nStdPubInstructIRHazeS}{0.959}
\newcommand{\nStdPubInstructIRAvgP}{32.43}
\newcommand{\nStdPubInstructIRAvgS}{0.913}
\newcommand{\nStdPubQuReCDnFifteenP}{34.26}
\newcommand{\nStdPubQuReCDnFifteenS}{0.934}
\newcommand{\nStdPubQuReCDnTwentyFiveP}{31.60}
\newcommand{\nStdPubQuReCDnTwentyFiveS}{0.892}
\newcommand{\nStdPubQuReCDnFiftyP}{28.34}
\newcommand{\nStdPubQuReCDnFiftyS}{0.806}
\newcommand{\nStdPubQuReCRainP}{38.80}
\newcommand{\nStdPubQuReCRainS}{0.985}
\newcommand{\nStdPubQuReCHazeP}{32.77}
\newcommand{\nStdPubQuReCHazeS}{0.985}
\newcommand{\nStdPubQuReCAvgP}{33.16}
\newcommand{\nStdPubQuReCAvgS}{0.920}
\newcommand{\nFivePubMoCEIRDnP}{31.34}
\newcommand{\nFivePubMoCEIRDnS}{0.887}
\newcommand{\nFivePubMoCEIRRainP}{38.04}
\newcommand{\nFivePubMoCEIRRainS}{0.982}
\newcommand{\nFivePubMoCEIRHazeP}{30.48}
\newcommand{\nFivePubMoCEIRHazeS}{0.974}
\newcommand{\nFivePubMoCEIRBlurP}{30.05}
\newcommand{\nFivePubMoCEIRBlurS}{0.899}
\newcommand{\nFivePubMoCEIRLowP}{23.00}
\newcommand{\nFivePubMoCEIRLowS}{0.852}
\newcommand{\nFivePubMoCEIRAvgP}{30.58}
\newcommand{\nFivePubMoCEIRAvgS}{0.919}
\newcommand{\nFivePubDFPIRDnP}{31.29}
\newcommand{\nFivePubDFPIRDnS}{0.889}
\newcommand{\nFivePubDFPIRRainP}{37.62}
\newcommand{\nFivePubDFPIRRainS}{0.978}
\newcommand{\nFivePubDFPIRHazeP}{31.64}
\newcommand{\nFivePubDFPIRHazeS}{0.979}
\newcommand{\nFivePubDFPIRBlurP}{28.82}
\newcommand{\nFivePubDFPIRBlurS}{0.873}
\newcommand{\nFivePubDFPIRLowP}{23.82}
\newcommand{\nFivePubDFPIRLowS}{0.843}
\newcommand{\nFivePubDFPIRAvgP}{30.64}
\newcommand{\nFivePubDFPIRAvgS}{0.913}
\newcommand{\nFivePubQuReCDnP}{31.56}
\newcommand{\nFivePubQuReCDnS}{0.891}
\newcommand{\nFivePubQuReCRainP}{39.23}
\newcommand{\nFivePubQuReCRainS}{0.986}
\newcommand{\nFivePubQuReCHazeP}{31.72}
\newcommand{\nFivePubQuReCHazeS}{0.982}
\newcommand{\nFivePubQuReCBlurP}{32.50}
\newcommand{\nFivePubQuReCBlurS}{0.936}
\newcommand{\nFivePubQuReCLowP}{24.23}
\newcommand{\nFivePubQuReCLowS}{0.867}
\newcommand{\nFivePubQuReCAvgP}{31.85}
\newcommand{\nFivePubQuReCAvgS}{0.932}
\newcommand{\nAppN}{150}
\newcommand{\nAppNSup}{130}
\newcommand{\nAppSupAcc}{1.000}
\newcommand{\nAppKeepCoords}{82}
\newcommand{\nAppAllRemove}{0.485}
\newcommand{\nAppAllKeep}{0.046}
\newcommand{\nObsLdaBalAcc}{0.997}
\newcommand{\nObsLdaBalAccPromptIR}{0.998}
\newcommand{\nObsChanceFive}{0.20}
\newcommand{\nObsNFive}{796}
\newcommand{\nObsRankMin}{9}
\newcommand{\nObsRankMax}{21}
\newcommand{\nObsRankDnFifteen}{20}
\newcommand{\nObsRankDnTwentyFive}{21}
\newcommand{\nObsRankDnFifty}{21}
\newcommand{\nObsRankRain}{10}
\newcommand{\nObsRankHaze}{9}
\newcommand{\nObsCostRankOne}{3.37}
\newcommand{\nObsCostRankOneLo}{3.22}
\newcommand{\nObsCostRankOneHi}{3.53}
\newcommand{\nObsRandRankOne}{0.708}
\newcommand{\nObsRandRankOneLo}{0.51}
\newcommand{\nObsRandRankOneHi}{0.926}
\newcommand{\nObsCostRankTwo}{5.01}
\newcommand{\nObsRandRankTwo}{2.01}
\newcommand{\nObsTrunkCostDnFifty}{1.15}
\newcommand{\nObsTrunkCostRain}{6.72}
\newcommand{\nCxAirNetParams}{8.93}
\newcommand{\nCxAirNetGmacs}{422.0}
\newcommand{\nCxAirNetMs}{44.9}
\newcommand{\nCxPromptIRParams}{35.59}
\newcommand{\nCxPromptIRGmacs}{172.7}
\newcommand{\nCxPromptIRMs}{32.5}
\newcommand{\nCxAdaIRParams}{28.78}
\newcommand{\nCxAdaIRGmacs}{161.7}
\newcommand{\nCxAdaIRMs}{37.8}
\newcommand{\nCxMoCEIRParams}{25.35}
\newcommand{\nCxMoCEIRGmacs}{96.5}
\newcommand{\nCxMoCEIRMs}{32.4}
\newcommand{\nCxOursParams}{26.16}
\newcommand{\nCxOursGmacs}{155.4}
\newcommand{\nCxOursMs}{32.3}